\pdfoutput=1

\documentclass[letterpaper]{article}
\usepackage[preprint]{aaai2027}
\usepackage[hyphens]{url}
\usepackage{graphicx}
\usepackage{natbib}
\usepackage{caption}
\usepackage{amsmath}
\usepackage{amssymb}
\usepackage{booktabs}
\usepackage{array}
\usepackage{tabularx}

\newcommand{\ci}[3]{\ensuremath{#1}\,{\scriptsize\ensuremath{[#2,\,#3]}}}

\title{From AI Advice to Audit Priority:\\
Evaluating Whether Human Dissent Improves Model-Risk Queues}
\author{
    Shuhao Mei\textsuperscript{\rm 1}\equalcontrib,
    Jinyang Li\textsuperscript{\rm 1}\equalcontrib,
    Yuxuan Wan\textsuperscript{\rm 2},
    Naibo Ji\textsuperscript{\rm 3},\\
    Ruoxi Yun\textsuperscript{\rm 1},
    Di Zhang\textsuperscript{\rm 4},
    Yihuan Chen\textsuperscript{\rm 5},
    Jinbo Sun\textsuperscript{\rm 1,3}\corresponding
}
\affiliations{
    \textsuperscript{\rm 1}Guangzhou Institute of Technology, Xidian University\\
    \textsuperscript{\rm 2}School of Humanities and Social Science, The Chinese University of Hong Kong, Shenzhen\\
    \textsuperscript{\rm 3}School of Life Science and Technology, Xidian University\\
    \textsuperscript{\rm 4}School of Engineering, Xizang Minzu University\\
    \textsuperscript{\rm 5}Department of Psychiatry, Xijing Hospital, Air Force Medical University\\
    meishuhao0510@gmail.com, sunjb@xidian.edu.cn
}

\begin{document}

\maketitle

\begin{abstract}
Human judgments formed after exposure to AI advice cannot serve as an independent reference standard for whether the AI is correct, yet human dissent from AI recommendations may still signal AI error. Under a fixed audit budget, the relevant question is not whether dissent identifies errors in isolation, but whether adding it to an existing risk-based ranking helps a queue of the same size capture more independently verified errors. We introduce a reader-aware, paired evaluation framework that uses only observed case--reader pairs and separates whether dissent enriches AI errors over random ranking (L1) from whether a prespecified update improves an existing risk queue (L2). Across the retrospective settings, dissent consistently concentrated AI errors near the front of the audit queue, but its incremental value over existing risk queues varied. In a separate held-out, single-center sleep-staging evaluation, the same prespecified update improved AI-error prioritization relative to the existing risk queue. Post hoc policy-sensitivity and exact pairwise-accounting analyses showed that AUROC gains could arise from resolving ties and repairing misorderings, whereas disrupting already-correct risk orderings could offset them. Together, these analyses show that added value depends on how informative dissent is, how well the baseline queue already orders cases and breaks ties, how much headroom remains, and how the update rule combines them. We therefore operationalize the audit value of human dissent as its marginal contribution to an existing queue and provide a local, testable basis for deciding whether a dissent-informed update should alter audit priorities under constrained budgets.
\end{abstract}

\begin{links}
    \link{Code \& Data}{https://github.com/yudaleng/dissent-audit-priority}
\end{links}

\section{Introduction}
\label{sec:introduction}

After an AI-assisted decision is completed, a system that records both the
model recommendation and the final human judgment can identify whether the
decision maker disagreed with the AI after seeing its advice. For institutions
able to independently review only a small fraction of cases, these logs provide
a readily available signal for prioritizing review. Prior work has found that
decision makers follow correct and erroneous AI advice at different rates
\citep{dearteaga2020case,reverberi2022collaboration}. This suggests that
dissent may contain information about AI errors, but does not establish that it
improves the operational audit ranking. In the settings considered here, model
outputs or failure predictions provide a risk-based queue against which the
contribution of dissent can be evaluated
\citep{corbiere2019confidence,chen2021chexbreak}. Under a fixed budget, updating
this queue with dissent does not create additional review slots; it only
reallocates them. Whenever a dissenting case enters the reviewed set, a case
that would otherwise have been selected is displaced. The adoption question is
therefore not whether dissent can find errors, but whether it adds value beyond
the existing model-risk queue.

Evaluating whether dissent improves an existing risk queue requires a clear
role for the trace and a clear baseline. Dissent is formed after the decision
maker sees the AI recommendation and is therefore an advice-conditioned
behavioral trace \citep{schroeder2025human}; it cannot directly serve as an
independent reference for AI correctness. AI errors must instead be determined
from reference outcomes established independently of this process. Even when a
dissent-based ranking concentrates more errors near the front of a queue than
random ranking, the existing risk queue may already capture that information
\citep{pencina2008added,pencina2012incremental}. We therefore distinguish two
evaluation targets. L1 compares dissent-based and random rankings to assess
whether dissent contains error information. L2 compares a prespecified
integrated queue with the existing risk queue to assess whether the update
provides additional error capture.

\begin{figure}[t]
  \centering
  \includegraphics[width=0.94\columnwidth]{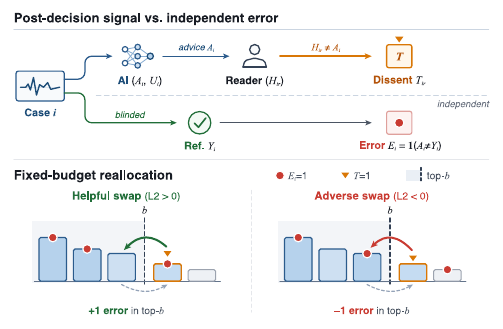}
  \caption{The institutional queue-update problem under a fixed budget. Top,
  dissent $T_{ir}$ is an advice-conditioned trace formed after AI advice $A_i$,
  whereas a blinded independent reference $Y_i$ defines AI error
  $E_i=\mathbf{1}(A_i\neq Y_i)$. Bottom, reallocating fixed top-$b$ review
  slots toward dissenting cases displaces incumbent-queue cases and can yield
  either a helpful swap (L2 $>0$) or an adverse swap (L2 $<0$).}
  \label{fig:intro-audit-priority}
\end{figure}

We present a paired evaluation framework for fixed-budget model auditing.
Independent reference outcomes define AI errors, and every comparison uses only
observed case--reader pairs. Candidate and baseline queues are evaluated
on the same cases and, for L2, under the same decision-maker realization;
fixed-budget Capture comparisons additionally match audit capacity. Alongside
whole-queue AUROC and multi-budget error capture, exact pairwise accounting
decomposes L2 AUROC changes into tie resolution, repairs, and disruptions.

We first apply the framework to three retrospective evidence units covering
five settings
\citep{reverberi2022collaboration,fogliato2021impact,moehring2025collabcxr}.
Dissent concentrated AI errors relative to random ranking in all five settings,
but adding dissent to the existing risk queue under the prespecified policy
yielded positive, negative, and inconclusive L2 results across units. Pairwise
accounting traced these differences to whether tie resolution and repairs
outweighed disruptions of already-correct risk orderings, showing that the
audit value of dissent depends on both the incumbent queue and the update rule.
After the framework and primary policy were frozen, we applied the same update
to a held-out, single-center inpatient sleep-staging task, where it yielded
positive L1 and L2 through both tie resolution and nontied repairs.

This paper makes three contributions.
\begin{enumerate}
  \item \textbf{Separating error signal from incremental queue value.} We split
  the adoption question into L1 (whether dissent outperforms random
  ranking) and L2 (whether a prespecified update improves the risk queue at
  equal budget).
  \item \textbf{Reader-aware paired evaluation and exact diagnostics.} We
  compare complete queues on observed case--reader pairs across audit budgets
  and decompose L2 AUROC into tie resolution, repairs, and disruptions.
  \item \textbf{Empirical heterogeneity and held-out clinical confirmation.}
  Across the three retrospective units, L1 was consistently positive, whereas
  prespecified L2 ranged from positive gains to negative discrimination and
  inconclusive outcomes. In contrast, the same frozen update achieved a
  positive local increment in held-out clinical sleep staging, showing that
  institutions must evaluate dissent locally against their own risk queue and
  policy before adoption.
\end{enumerate}

\section{Related Work}
\label{sec:related-work}

\paragraph{Disagreement-triggered review and institutional quality assurance.}
Care-provider quality assurance extends predeployment validation to local
implementation and continuous monitoring, combining computational checks with
review procedures \citep{lundstrom2023quality}. Disagreement supplies one such
review trigger. Clinical ethics frames clinician--AI disagreement as grounds
for another human opinion while retaining human responsibility for the
ultimate diagnosis \citep{kempt2022responsibility}. Empirically,
\citet{sanchez2023disagreement} use real radiology interactions to characterize
clinician--AI disagreement and simulate second reading;
\citet{topff2024double} and ACR Assess-AI \citep{coombs2026assessai} use
AI--report discrepancies to identify omissions and support institutional
review; and \citet{karbalaie2026crossmodel} map intermodel disagreement to the
workload--error-recall tradeoff. These studies establish disagreement as a
review signal and workload-allocation device, but mainly evaluate second
reads, reporting omissions, standalone disagreement queues, or intermodel
risk maps. We instead study observed AI-assisted decisions, define AI errors
using an independent reference, and compare the prespecified integrated queue
with the incumbent model-risk queue on the same cases, matching capacity for
fixed-budget Capture.

\paragraph{Advice-conditioned behavior and evaluation.}
The organizational judge--advisor literature distinguishes pre-advice
judgments, advice utilization, confidence, and final accuracy
\citep{bonaccio2006advice}. In AI-assisted settings, real decisions and medical
experiments show different adherence to correct and erroneous algorithmic
advice \citep{dearteaga2020case,reverberi2022collaboration}. AI-focused work
further models response as activation and integration, and separates the
probability of following advice from the ability to discriminate informative
advice \citep{vodrahalli2022trust,guo2024decision}. Model advice can also shape
subsequent human labels; reusing those assisted labels to evaluate the same
model biases evaluation toward it \citep{schroeder2025human}.
Post-intervention research separately evaluates models when interventions
change observed outcomes and compares human-alone, human-with-AI, and AI-alone
systems \citep{chen2026intervention,benmichael2025aihelp}. These literatures
evaluate advice use, final decisions, assisted labels, or counterfactual
performance. We instead use independent outcomes to define AI errors and ask
whether advice-conditioned dissent improves a post-decision audit queue.

\paragraph{Incremental evaluation over existing risk queues.}
Selective classification uses confidence to trade prediction coverage against
error risk \citep{geifman2017selective}. Failure-prediction methods construct
model-native error-risk scores from representations, outputs, or case features
\citep{corbiere2019confidence,chen2021chexbreak}. These methods provide the
conceptual baseline for an existing model-risk queue; we treat dissent as an
auxiliary signal to be evaluated relative to that baseline. Clinical
risk-prediction research distinguishes a new marker's association with an
outcome from its incremental value over an existing model. It also shows that
incremental discrimination depends on baseline-model strength and that overall
discrimination need not agree with value at a specific decision point
\citep{pencina2008added,pencina2012incremental,steyerberg2012incremental}.
Under fixed-budget auditing, this principle requires a direct comparison
between a prespecified queue update and the existing risk queue; error
enrichment relative to random ranking is insufficient as an adoption
criterion.

\paragraph{Decision-time routing and post-decision local evaluation.}
Learning to defer also allocates limited human attention, but it operates at
the original decision stage and routes cases to a model or expert, potentially
accounting for expert costs, dependent errors, and workload
\citep{mozannar2020consistent,wei2024dependence,alves2024cost}. Multi-reader
multi-case studies provide a statistical basis for reference standards,
case--reader dependence, and paired performance comparisons
\citep{obuchowski2022mrmc}. We focus on local incremental evaluation after the
original AI-assisted decision, using only observed
case--reader pairs and comparing a prespecified use of the
trace with the existing risk queue. This connects advice-conditioned human traces, incumbent model-risk
queues, and fixed-budget adoption decisions.

\section{Incremental Evaluation over an Existing Risk Queue}
\label{sec:reader-aware-audit-framework}

\subsection{Audit Adoption Question and Data Objects}
\label{sec:audit-setting-objects}

We evaluate rankings for auditing AI errors after a human--AI decision has been
completed. The objects being ranked are referred to as queue items. An item may
be a case or a fixed time segment nested within a higher-level record. When
audit capacity is constrained by a fixed budget, the objective is to cover more
AI errors verified by independent reference outcomes near the front of the
queue while holding the expected review-set size constant.

We first fix the evaluation target and then construct its estimator. L1 asks
whether dissent contains error information relative to random ranking. L2 then
asks whether a prespecified queue update improves the model-risk queue
available before dissent is incorporated. Only L2 directly informs whether the
existing ranking should be changed. Our reader-aware design evaluates
both targets on observed item--reader pairs.

Each empirical setting $k$ specifies a dataset, a prediction task, and a reader
cohort, with finite item set $\mathcal I_k$ ($n=|\mathcal I_k|$) and binary or
multiclass label space $\mathcal Y_k$. At routing time, each item
$i\in\mathcal I_k$ has an AI recommendation $A_i\in\mathcal Y_k$ and a
model-risk score $U_i\in[0,1]$, with larger values indicating higher audit
priority. At evaluation time, an independent reference process establishes the
outcome $Y_i\in\mathcal Y_k$, which defines the AI-error indicator
$E_i=\mathbf{1}(A_i\neq Y_i)$. Here, independence means that the process used
to establish $Y_i$ is separate from the decision-maker judgment formed after AI
advice. Because AI advice can alter subsequent human judgments
\citep{schroeder2025human}, decision records construct only the dissent trace
$T_{ir}$ below, while $Y_i$ solely defines $E_i$ and evaluates queues.

\begin{figure*}[t]
  \centering
  \includegraphics[width=0.96\textwidth]{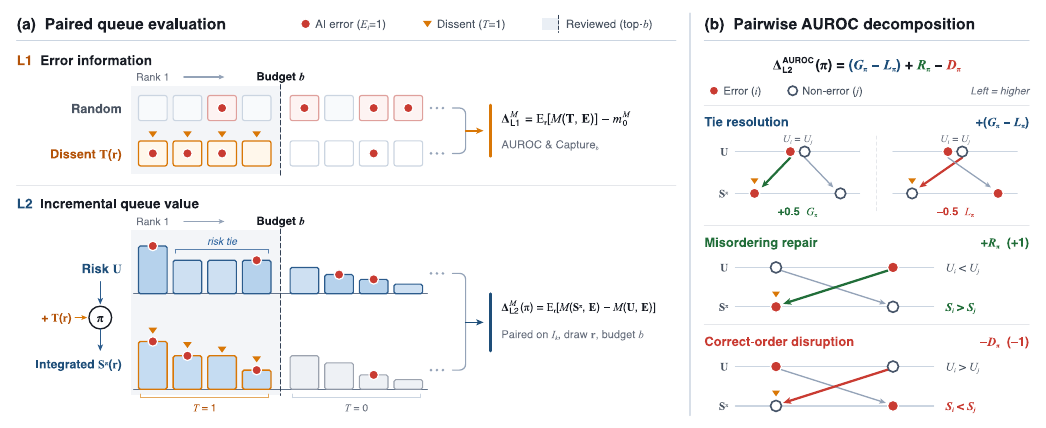}
  \caption{Technical implementation of paired estimation and queue
  diagnostics. (a) L1 compares the dissent queue $\mathbf T(\mathbf r)$ with
  uniform random ranking, whereas L2 compares the integrated queue
  $\mathbf S^\pi(\mathbf r)$ with the incumbent model-risk queue $\mathbf U$ on
  the same item set and under the same decision-maker realization $\mathbf r$;
  fixed-budget Capture comparisons additionally match top-$b$ audit capacity.
  (b) Exact pairwise accounting decomposes
  $\Delta_{\mathrm{L2}}^{\operatorname{AUROC}}(\pi)$ into net tie resolution
  $(G_\pi-L_\pi)$ and misordering repair ($R_\pi$) minus correct-order
  disruption ($D_\pi$).}
  \label{fig:dissent-evaluation-framework}
\end{figure*}

\subsection{Dissent Traces and Reader-Aware Queue Design}
\label{sec:trace-design-policies}

Let the nonempty set $R_i$ contain the observed decision makers for item $i$,
and let $H_{ir}$ denote the judgment formed by decision maker $r\in R_i$ after
seeing the AI recommendation. A setting-specific adapter $g_k$ encodes an
unambiguous opposing judgment as the binary dissent trace
$T_{ir}=g_k(A_i,H_{ir})\in\{0,1\}$.
Each adapter uses the response scale from its source study. Variables,
thresholds, and filters are detailed in the empirical setup and extended
version.

The framework targets routine high-workload workflows in which time and
staffing constraints leave each case to a single decision maker, allowing
post hoc auditing to reuse that recorded post-AI judgment without extra reads.
In multi-reader datasets, uniformly sampling one observed decision maker per
item and averaging queue metrics over selections estimates expected
single-reader queue performance, whereas aggregating multiple readers evaluates
a multi-reader workflow. For $n=|\mathcal I_k|$ items, one decision-maker
realization is $\mathbf r=(r_1,\ldots,r_n)$ with distribution
\begin{equation}
\Pr(\mathbf r)=\prod_{i=1}^{n}\frac{1}{|R_i|},
  \qquad r_i\in R_i .
  \label{eq:reader-design-distribution}
\end{equation}
Every sampled trace comes from an observed item--reader pair, although
the design does not reproduce the original multi-item assignment or workload
process; when $|R_i|=1$, it reduces to the observed trace. An integration
policy $\pi$ maps each item's risk score $U_i$ and sampled dissent trace
$T_{ir_i}$ to an audit-priority score
$S_i^\pi(\mathbf r)=\pi(U_i,T_{ir_i})$. Candidate and baseline queues
share the same realization $\mathbf r$, isolating changes in the ranking rule.

To freeze one transparent, training-free rule across settings without fitting
setting-specific weights, we prespecify the fixed-additive policy
\begin{equation}
  S_i^{\mathrm{add}}(\mathbf r)=U_i+T_{ir_i}.
  \label{eq:fixed-additive-primary}
\end{equation}
With $U_i\in[0,1]$ and $T_{ir_i}\in\{0,1\}$, the policy ranks almost all
dissenting items ahead of nondissenting items and uses model risk to order
items within each group. Explanatory policy-sensitivity analyses additionally
compare three training-free rules (risk-first, where dissent breaks only risk
ties; equal-rank fusion; and dissent-first, where risk breaks only dissent
ties) together with cross-fitted learned fusion, with full formulas given in
the extended version. Because L2 remains indexed by policy $\pi$, it evaluates
a given queue update rather than the optimal fusion rule, and calibrated
monotone fusion may achieve higher local gains.

\subsection{Two Targets: Error Information and Incremental Value}
\label{sec:l1-l2-targets}

Let $\mathbf T(\mathbf r)$, $\mathbf S^\pi(\mathbf r)$, $\mathbf U$, and
$\mathbf E$ denote the trace, candidate-score, model-risk, and AI-error vectors
for all items in a setting, and let $M(\mathbf s,\mathbf E)$ be a queue metric.
The expected metric under uniform random ranking is $m_0^M=1/2$ for AUROC and
$m_0^M=b$ for $\operatorname{Capture}_b$.

\paragraph{L1: error information relative to random ranking.}
\begin{equation}
  \Delta_{\mathrm{L1}}^M
  =
  \mathbb E_{\mathbf r}
  \!\left[
    M\!\left(\mathbf T(\mathbf r),\mathbf E\right)
  \right]
  -m_0^M .
  \label{eq:l1}
\end{equation}
$\Delta_{\mathrm{L1}}^M>0$ means that the dissent trace places AI errors
earlier in the queue than random ranking.

\paragraph{L2: incremental value over the model-risk queue.}
\begin{equation}
  \Delta_{\mathrm{L2}}^M(\pi)
  =
  \mathbb E_{\mathbf r}
  \!\left[
    M\!\left(\mathbf S^\pi(\mathbf r),\mathbf E\right)
    -
    M\!\left(\mathbf U,\mathbf E\right)
  \right].
  \label{eq:l2}
\end{equation}
This difference is paired on the same item set and under the same
decision-maker realization; Capture contrasts additionally use the same audit
budget.
$\Delta_{\mathrm{L2}}^M(\pi)>0$ means that policy $\pi$ assigns higher audit
priority to AI errors on this support. L1 measures error information in the
trace relative to random ranking; L2 measures the marginal contribution of that
information under a particular risk queue and integration policy. Positive L1
therefore does not imply positive L2. L2's direction depends jointly on trace
informativeness, baseline ordering, ties, headroom, and policy.

\subsection{Fixed-Budget Evaluation Metrics}
\label{sec:fixed-budget-metrics}

All L1 and L2 contrasts use AUROC and the fixed-budget error-capture rate
$\operatorname{Capture}_b$. Let $n_1=\sum_iE_i$ and $n_0=n-n_1$. AUROC
evaluates the full queue when $n_1,n_0>0$, whereas
$\operatorname{Capture}_b$ (for $n_1>0$ and $0<b\leq 1$) is the share of
AI errors captured at expected capacity $m_b=bn$.

For score vector $\mathbf s$, let $\tau_b$ denote the observed budget-boundary
score with $H_b=\{i:s_i>\tau_b\}$, $G_b=\{i:s_i=\tau_b\}$ ($|G_b|\geq 1$), and
$|H_b|<m_b\leq |H_b|+|G_b|$. Define $\alpha_b=(m_b-|H_b|)/|G_b|$. Then
\begin{equation}
  \operatorname{Capture}_b(\mathbf s,\mathbf E)
  =
  \frac{
    \sum_{i\in H_b}E_i
    +
    \alpha_b\sum_{i\in G_b}E_i
  }{
    n_1
  }.
  \label{eq:fractional-tie-capture}
\end{equation}
At the budget boundary, this definition assigns each item in the tied group a fractional weight of $\alpha_b$. This ensures that all queues are evaluated at the same expected audit capacity and makes comparisons invariant to arbitrary tie breaking. $\operatorname{Capture}_b$ differences are reported in percentage points (pp).

\subsection{Queue Diagnostics: Exact Pairwise Accounting}
\label{sec:exact-pairwise-diagnostics}

For an AI-error/non-error item pair $(i,j)$, define
\begin{equation}
  c(s_i,s_j)=
  \begin{cases}
    1,   & s_i>s_j,\\
    0.5, & s_i=s_j,\\
    0,   & s_i<s_j.
  \end{cases}
  \label{eq:pairwise-concordance}
\end{equation}
Let $q_i=|R_i|^{-1}\sum_{r\in R_i}T_{ir}$. For fixed policies whose pairwise
ordering depends only on $(U_i,U_j)$ and the pair's trace states (including
fixed-additive), averaging exactly over the four trace-state combinations via
$q_i$ and $q_j$ separates the concordance change into
beneficial tie resolution $G_\pi$, adverse tie resolution $L_\pi$,
misordering repair $R_\pi$, and correct-order disruption $D_\pi$. The
pairwise representation of AUROC gives
\begin{equation}
  \Delta_{\mathrm{L2}}^{\operatorname{AUROC}}(\pi)
  =
  (G_\pi-L_\pi)+R_\pi-D_\pi .
  \label{eq:pairwise-accounting-identity}
\end{equation}
Risk-first preserves every nontied risk ordering, so
$R_\pi=D_\pi=0$. This identity specifies which ranking changes drive the net
increment without claiming causation; full summation formulas appear in the
extended version.

\subsection{Uncertainty Matched to the Observed Structure}
\label{sec:reader-aware-inference}

For retrospective data in which an item can be evaluated by multiple decision
makers \citep{obuchowski2004mrmc,obuchowski2022mrmc}, point estimates use the
design average in Equation~\eqref{eq:reader-design-distribution}. A crossed
bootstrap resamples items with replacement and assigns each global
decision-maker identity a weight
$W_r^*\stackrel{\mathrm{iid}}{\sim}\operatorname{Exp}(1)$. The
decision-maker-weighted trace probability is
\begin{equation}
  q_i^*
  =
  \frac{\sum_{r\in R_i}W_r^*T_{ir}}
       {\sum_{r\in R_i}W_r^*},
  \label{eq:crossed-reader-draw}
\end{equation}
where the same $W_r^*$ applies to every item evaluated by that decision maker.
AUROC integrates exactly over the candidate states $T=0$ and $T=1$ for each
item. Capture uses nested Monte Carlo because it depends on the joint
realization of the full queue. Candidate and baseline queues share the item
sample, reader weights, and sampling draw.

For a validation queue in which multiple items are nested within one record
and each record is reviewed by only one observed person, the decision-maker
sampling design reduces to the observed trace. Intervals instead use a
hierarchy-matched two-stage bootstrap that first resamples personnel and then
resamples records within personnel, retaining every item in each selected
record. Both
inferential procedures target the current observed support; neither establishes
transport to new decision makers, institutions, or time periods.

The main text reports pointwise 95\% confidence intervals (CIs) for each metric and simultaneous
confidence bands across the five prespecified Capture budgets within a
comparison. The empirical setup specifies the budgets, evidence rules, and
inferential unit for each dataset. Sampling counts and estimator details are
provided in the extended version, and implementation code is publicly
available.

\section{Empirical Setup}
\label{sec:empirical-setup}

\subsection{Retrospective Evidence and Held-Out Clinical Confirmation}
\label{sec:empirical-evidence-units}

The retrospective analysis covers five settings from three evidence units;
Table~\ref{tab:primary-original-queue} reports their items, AI errors, decision
makers, risk levels, and estimates. Here, ``incumbent queue'' denotes a risk-only
comparator reconstructed from routing-time model outputs in the source data,
not a documented deployed audit workflow. A held-out polysomnography (PSG) queue separately tests
the frozen primary comparison.

\providecommand{\ResultsEstCI}[3]{\shortstack[r]{#1\\{[#2,\,#3]}}}
\providecommand{\ResultsSigCI}[3]{\shortstack[r]{#1\\{[#2,\,#3]}}}

\begin{table*}[!t]
\centering
{
\small
\begin{tabular*}{\textwidth}{@{\extracolsep{\fill}}lrrrrrrr@{}}
\toprule
\multicolumn{1}{l}{} &
\multicolumn{2}{c}{Queue context} &
\multicolumn{2}{c}{Incumbent queue} &
\multicolumn{3}{c}{Primary contrasts} \\
\cmidrule(lr){2-3}\cmidrule(lr){4-5}\cmidrule(l){6-8}
\shortstack[l]{Evidence unit /\\setting} &
\shortstack[r]{Queue items/\\AI errors} &
\shortstack[r]{Decision\\makers} &
\shortstack[r]{Risk\\levels} &
\shortstack[r]{Risk\\AUROC} &
\shortstack[r]{L1 $\Delta$AUROC\\vs.\ random} &
\shortstack[r]{L2 $\Delta$AUROC\\vs.\ risk} &
\shortstack[r]{L2 $\Delta$Capture\\@20 (pp)} \\
\midrule
\multicolumn{8}{l}{\textit{Reverberi (retrospective unit 1; shared cases)}} \\
\quad Expert
  & 472/73 & 10 & 2 & 0.6205
  & \ResultsSigCI{+0.1349}{+0.0948}{+0.1779}
  & \ResultsSigCI{+0.0877}{+0.0588}{+0.1196}
  & \ResultsSigCI{+17.29}{+11.60}{+23.71} \\
\addlinespace[1.5pt]
\quad Non-expert
  & 472/73 & 11 & 2 & 0.6205
  & \ResultsSigCI{+0.1009}{+0.0633}{+0.1399}
  & \ResultsSigCI{+0.0607}{+0.0325}{+0.0894}
  & \ResultsSigCI{+12.27}{+6.86}{+18.02} \\
\addlinespace[1.5pt]
\multicolumn{8}{l}{\textit{Fogliato (retrospective unit 2)}} \\
\quad \shortstack[l]{Crowdsourced lay\\participants}
  & 1,983/652 & 271 & 66 & 0.6202
  & \ResultsSigCI{+0.0254}{+0.0059}{+0.0445}
  & \ResultsSigCI{$-$0.0322}{$-$0.0511}{$-$0.0131}
  & \ResultsEstCI{$-$1.21}{$-$3.99}{+1.64} \\
\addlinespace[1.5pt]
\multicolumn{8}{l}{\textit{Collab-CXR (retrospective unit 3; shared reader study)}} \\
\quad Airspace opacity
  & 319/47 & 227 & 55 & 0.8212
  & \ResultsSigCI{+0.1501}{+0.1161}{+0.1840}
  & \ResultsEstCI{+0.0066}{$-$0.0130}{+0.0274}
  & \ResultsEstCI{$-$0.63}{$-$10.76}{+9.08} \\
\addlinespace[1.5pt]
\quad Cardiomediastinal
  & 324/34 & 227 & 48 & 0.8131
  & \ResultsSigCI{+0.1881}{+0.1436}{+0.2318}
  & \ResultsEstCI{+0.0138}{$-$0.0163}{+0.0466}
  & \ResultsEstCI{$-$0.97}{$-$15.74}{+13.61} \\
\midrule
\multicolumn{8}{l}{\textit{Held-out clinical confirmation: single-center inpatient PSG (169 records)}} \\
\quad 30-second epochs
  & 164,779/37,202 & 21 & 101 & 0.7374
  & \ResultsSigCI{+0.1206}{+0.0922}{+0.1550}
  & \ResultsSigCI{+0.0267}{+0.0131}{+0.0423}
  & \ResultsSigCI{+3.96}{+1.55}{+6.94} \\
\bottomrule
\end{tabular*}
}
\caption{Queue context and primary reader-aware contrasts in retrospective and
held-out clinical evidence. L1 compares dissent against uniform random ranking,
and L2 compares the prespecified fixed-additive queue ($S_i^{\mathrm{add}}=U_i+T_{ir_i}$) against the
incumbent model-risk queue $\mathbf U$. Bracketed values are pointwise 95\% bootstrap
confidence intervals; $\Delta$Capture@20 reports error-capture differences at
the 20\% audit budget in percentage points (pp).}
\label{tab:primary-original-queue}
\end{table*}

The Reverberi unit \citep{reverberi2022collaboration} uses fully crossed expert
and non-expert groups on shared colonoscopy cases. Histopathology provides the
independent reference, low AI confidence defines
$U_i=\mathbf{1}(\text{AI confidence}=\text{low})$, and an opposing diagnosis
defines $T_{ir}=1$. The Fogliato rearrest-risk experiment
\citep{fogliato2021impact} uses the observed outcome as reference; given the
model probability $p_i$, $U_i=2[(1-A_i)p_i+A_i(1-p_i)]$, and $T_{ir}=1$ when
the final judgment differs from the model recommendation. In the controlled
remote Collab-CXR study \citep{moehring2025collabcxr}, two pathologies share
radiographs and readers; five experts establish the references, and given AI
probability $p_i$, $A_i=\mathbf{1}(p_i>0.5)$, $U_i=1-|2p_i-1|$, and crossing
$0.5$ after AI advice defines $T_{ir}=1$.
Additional trace details and Collab-CXR attrition appear in the extended
version.

After the evaluation framework and primary policy were frozen, we applied the
unchanged rule to a held-out, single-center inpatient PSG queue accessed
separately from the three retrospective units. Outside routine workflows, one
chief physician independently scored all 30-second reference stages from
scratch in Philips software without auto-drafts or access to current or prior
AI outputs or technician edits, avoiding inter-rater adjudication conflicts.
Reference labels derive solely from this scoring, whereas $T_{ir}=1$ when a
uniformly trained technician changes the stage after AI advice, paired with
$U_i=1-c_i/100$ for the 0-to-100 machine stage-confidence score $c_i$. Each de-identified record maps to one of
21 pseudonymized technicians, reflecting actual site staffing under two-stage
technician--record clustering.

\subsection{Comparison Policies and Evidence Tiers}
\label{sec:empirical-analysis-hierarchy}

L1 compares dissent with random ranking using Equation~\eqref{eq:l1}; every L2
comparison uses the incumbent model-risk queue $\mathbf U$. The retrospective
primary analysis and held-out confirmation use the same frozen fixed-additive
policy in Equations~\eqref{eq:fixed-additive-primary} and \eqref{eq:l2}.
Risk-first, equal-rank fusion, dissent-first, and exact pairwise
accounting are post hoc explanatory analyses, not policy reselection.

\subsection{Inference and Evidence Rules}
\label{sec:empirical-inference}

We prespecify audit budgets of 5\%, 10\%, 20\%, 30\%, and 40\%. Retrospective
analyses use a crossed bootstrap matched to the observed item--reader
structure; the held-out confirmation uses a two-stage bootstrap over
technicians and then PSG records within technicians. Candidate and baseline
queues share samples and random realizations. AUROC has pointwise 95\%
intervals, while Capture has budget-specific intervals and a simultaneous 95\%
band across the five budgets.

Positive evidence requires the $\Delta$AUROC interval and pointwise
$\Delta$Capture intervals at no fewer than three budgets to lie entirely above
$0$; full policy harm reverses both criteria. An AUROC interval entirely below
$0$ without the full Capture harm criterion is negative discrimination; other
evaluable nondirectional results are inconclusive, and results with
insufficient metric support are not evaluable.

This five-budget rule is a study-level evidence classification across
prespecified capacities. For an institution operating at a fixed capacity
$b^*$, the directly relevant local ranking contrast is the paired
$\Delta\operatorname{Capture}_{b^*}$ with its uncertainty interval;
$\Delta$AUROC remains a budget-free whole-queue diagnostic. Neither contrast
alone determines deployment.

Under null L1 simulations, false directional classifications occurred in at
most 4.5\% of datasets. Full operating characteristics are reported in the
extended version.

\section{Results}
\label{sec:results}

\subsection{Dissent Contained Error Information in All Five Retrospective Settings}
\label{sec:results-l1}

\begin{figure}[t]
  \centering
  \includegraphics[width=0.98\columnwidth]{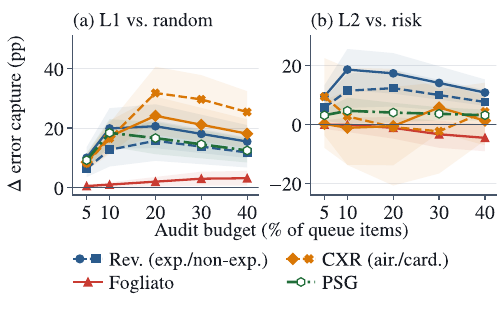}
  \caption{AI-error capture differences (pp) at fixed audit budgets.
  (a) L1 compares dissent with random ranking.
  (b) L2 compares the prespecified fixed-additive queue with the
  incumbent model-risk queue. Lines show point estimates and shading shows the
  95\% simultaneous confidence band across the five budgets (5\% to 40\%).
  Colors identify evidence units; markers and line styles distinguish settings.}
  \label{fig:budget-capture-curves}
\end{figure}

Dissent concentrated AI errors in all five retrospective settings. In
Table~\ref{tab:primary-original-queue}, every L1 $\Delta$AUROC interval is
above $0$, with point estimates from $0.0254$ to $0.1881$. In
Figure~\ref{fig:budget-capture-curves}(a), the error-capture differences and
their simultaneous confidence bands are also positive across the prespecified
budgets in all five settings. Dissent therefore contains error information
relative to random ranking in each of the three retrospective evidence units.
The two Reverberi groups share cases, and the two Collab-CXR settings share a
reader study; these results constitute three evidence units, not five
independent replications. The retrospective findings show that dissent can
serve as a candidate audit signal, but do not yet show whether it improves an existing
risk queue.

\subsection{Error Information Did Not Imply Queue Gains}
\label{sec:results-l2}

Among the retrospective evidence units, a complete positive increment over the
existing risk queue was established only in the Reverberi unit. Under the
prespecified fixed-additive policy, expert and non-expert $\Delta$AUROC were
$0.0877$ [0.0588, 0.1196] and $0.0607$ [0.0325, 0.0894], respectively. Error
capture at the 20\% budget increased by 17.29 and 12.27 pp, and
the five-budget simultaneous confidence bands were positive. Sharing cases, the two groups form one positive primary evidence unit.

Fogliato $\Delta$AUROC was $-0.0322$ [$-0.0511$, $-0.0131$], whereas
$\Delta$Capture@20 was $-1.21$ [$-3.99$, 1.64] pp. The policy
therefore produced negative discrimination, but the multi-budget capture
results did not establish full policy harm. Both the $\Delta$AUROC and
$\Delta$Capture@20 intervals included $0$ in the two Collab-CXR settings.
Figure~\ref{fig:budget-capture-curves}(b) shows the same overall L2 pattern
across all five audit budgets. Informativeness relative to random ranking
therefore cannot substitute for an incremental comparison against the existing
risk queue. An adoption decision requires comparing the complete integrated
queue with the incumbent risk queue.

\subsection{Policy Sensitivity and Pairwise Accounting}
\label{sec:results-policy}
\label{sec:results-pairwise}

We compared the prespecified fixed-additive policy with post hoc risk-first,
dissent-first, equal-rank fusion, and 5-fold case-level cross-fitted ridge
logistic fusion (Tables~A1 and A7--A9 of the extended version). Both Reverberi
groups retained positive AUROC intervals and Capture lower bounds at every
budget under all four training-free rules, whereas cross-fitted logistic
weights yielded positive AUROC point estimates whose 95\% intervals crossed
$0$. In Fogliato and Collab-CXR, neither the milder training-free rules nor
cross-fitted logistic fusion produced confirmed Capture gains over risk alone,
indicating that informative dissent without queue gains is not merely an
artifact of the fixed-additive rule. Reweighting Reverberi readers also preserved
positive L2 conclusions. Across 42 unequal-workload runs that halved or doubled
each reader's weight in turn, all L2 95\% intervals stayed above $0$ with
shifts under $0.0047$ in AUROC and $0.93$ pp in Capture; across
expert-to-non-expert weights from $0.25$ to $4$ in the pooled 21-reader set, L2
AUROC ranged from $0.0657$ to $0.0819$ and Capture@20 from $13.22$ to $16.20$
pp, with all five schemes keeping 95\% intervals above $0$.

Exact accounting (Figure~\ref{fig:pairwise-decomposition}) attributed the
Reverberi gains mainly to baseline-tie resolution, Fogliato's pattern to
disruptions outweighing repairs, and Collab-CXR to near cancellation. Although
baseline AUROC and tie rate set the shares of tied, misordered, and rightly
ordered pairs, nontied reordering can flip L2's sign depending on where dissent
falls, and AUROC gains do not guarantee fixed-budget Capture gains (extended
version, Table~A3, Figure~A1).

\subsection{Held-Out PSG Supported a Positive Increment}
\label{sec:results-heldout-confirmation}

\begin{figure}[!t]
  \centering
  \includegraphics[width=0.98\columnwidth]{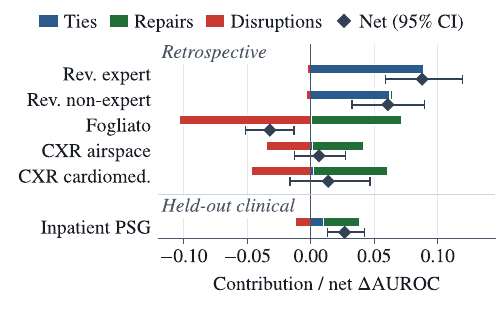}
  \caption{Exact pairwise accounting for the prespecified fixed-additive
  policy. Bars show net tie resolution, misordering repair, and
  correct-order disruption (plotted negatively). Diamonds and error bars show
  net $\Delta$AUROC and pointwise 95\% CIs. The first five rows are
  retrospective explanatory evidence; inpatient PSG is the held-out clinical
  confirmation.}
  \label{fig:pairwise-decomposition}
\end{figure}

On the PSG queue held out from method development, dissent was informative
versus random ranking (L1 $\Delta$AUROC $=0.1206$ [0.0922, 0.1550]), and the
same prespecified fixed-additive queue outperformed the incumbent risk queue
(L2 $\Delta$AUROC $=0.0267$ [0.0131, 0.0423]; $\Delta$Capture@20 $=3.96$
[1.55, 6.94] pp); all five Capture budgets had positive pointwise and
simultaneous lower bounds (Table~\ref{tab:primary-original-queue};
Figure~\ref{fig:budget-capture-curves}). Exact pairwise accounting decomposed
the L2 gain into tie resolution plus a larger nontied-repair term minus
disruptions (Figure~\ref{fig:pairwise-decomposition}). This site-local result
shows that positive L2 is not confined to coarse baseline ties. Compared with
prioritizing technician changes alone at 20\% capacity, the integrated queue
raised original AI-error capture from 36.63\% to 47.33\% ($+10.70$ pp, 95\% CI
[6.94, 14.06]). Because modified epochs occupy only 10.15\% of the queue,
model risk productively ranks the remaining unmodified slots.

\section{Discussion}
\label{sec:discussion}

The retrospective analyses show why an informative trace need not improve an
existing risk queue. Dissent resolved coarse risk ties in Reverberi, but
disruptions outweighed repairs in Fogliato and approximately canceled them in
Collab-CXR. Its incremental value therefore depends jointly on trace
informativeness, baseline ordering, tie structure, remaining headroom, and the
integration policy. The decomposition explains ranking changes, not causal
mechanisms.

In practice, L1 serves as an initial screen, whereas local paired L2 testing
provides direct operational evidence on whether a prespecified dissent update
improves an institution's existing risk queue at equal capacity. At a target
capacity $b^*$, positive, negative, or inconclusive paired
$\Delta\operatorname{Capture}_{b^*}$ respectively supports, argues against, or
fails to support reallocating audit slots. Auditing original AI errors,
including errors already corrected by humans, directly supports model failure
analysis and drift monitoring. In PSG, matching the original-AI-error coverage
achieved by risk-only review at 20\% capacity required 17.72\% of slots
(11.40\% fewer, 95\% CI [4.31\%, 21.78\%]), allowing up to 12.9\% higher unit
review cost (95\% CI [4.5\%, 27.8\%]) at equal overhead with no higher total
added-audit cost. Extending the same ranking to post-AI
final human errors also yielded a $+4.05$ pp net capture gain at 20\% capacity
(43.70\% vs.\ 39.65\%, 95\% CI [1.65, 6.89]) by catching human overrides of
correct AI predictions, even though residual AI-error capture was 5.62 pp lower
(95\% CI [$-9.02$, $-3.50$]). Deployment decisions further require locally weighting error severity, review
time, and fairness.

The held-out PSG evaluation provides a post-freeze test in a new clinical task
and shows that positive L2 can arise from nontied repairs against a fine-grained
baseline. As a single-center study, it extends evidence beyond the
retrospective units while leaving prospective clinical outcomes, cross-site
generalization, and temporal drift for future work.
\section{Conclusion}
\label{sec:conclusion}

We distinguish error information in post-AI dissent relative to random ranking
(L1) from its incremental value under a prespecified update to an existing
model-risk queue (L2). Across three retrospective evidence units, L1 was
consistently positive, whereas L2 varied with the incumbent ordering and
integration policy. Under the prespecified policy, exact pairwise accounting
traced this variation to tie resolution and repairs minus disruptions; the
same frozen update then yielded a positive site-local increment in the
held-out PSG task. Institutions should
therefore change audit priorities only after a local, paired, reader-aware L2
evaluation with independently established outcomes.

\section*{Ethical Statement}

We conducted secondary analyses of the Reverberi, Collab-CXR, and Fogliato
datasets, whose source studies report ethics review and consent. The
single-center inpatient PSG study was approved by the Medical Ethics Committee
of the First Affiliated Hospital of the Air Force Medical University (Xijing
Hospital; approval No.\ KY20232257-C-1); recruitment and data collection
followed the approved protocol (including its consent provisions), and this
post-decision audit evaluation introduced no new patient intervention. All
workflows retain only pseudonymous case and reader IDs, neither re-identify
nor rank readers, and report only aggregate metrics.
 
\bibliography{aaai2027}

\clearpage
\onecolumn
\appendix
\setcounter{secnumdepth}{1}
\setcounter{table}{0}
\setcounter{figure}{0}
\setcounter{equation}{0}
\renewcommand{\thetable}{A\arabic{table}}
\renewcommand{\thefigure}{A\arabic{figure}}
\renewcommand{\theequation}{A\arabic{equation}}
\linespread{1.06}\selectfont
\setlength{\parskip}{3pt}
\renewcommand{\arraystretch}{1.14}
\captionsetup{font=small,skip=6pt}
\renewcommand{\topfraction}{0.88}
\renewcommand{\bottomfraction}{0.85}
\renewcommand{\textfraction}{0.10}
\renewcommand{\floatpagefraction}{0.75}
\makeatletter
\def\section{\@startsection{section}{1}{\z@}{-2.8ex plus -0.5ex minus -.2ex}{1.0ex plus 0.2ex}{\Large\bfseries\raggedright}}
\def\subsection{\@startsection{subsection}{2}{\z@}{-2.0ex plus -0.4ex minus -.2ex}{0.7ex plus 0.2ex}{\large\bfseries\raggedright}}
\makeatother

\begin{center}
  {\LARGE\bfseries Technical Appendix\par}
\end{center}
\vspace{4pt}

\noindent Appendix Contents.\par\smallskip\noindent
{\small
\begin{tabularx}{\textwidth}{@{}lXl@{}}
\toprule
Section & Topic & Tables \& Figures \\
\midrule
Section~\ref{sec:method-details} & Methodological Details and Exact Pairwise Accounting & Eqs.~(A1)--(A5) \\
Section~\ref{sec:policy-structure} & Policy Sensitivity and Queue Structure Diagnostics & Tables~\ref{tab:policy}--\ref{tab:coarsening}, Fig.~\ref{fig:geometry} \\
Section~\ref{sec:data-trace-audits} & Dataset Attrition, Trace Semantics, and Reader Support & Tables~\ref{tab:attrition}--\ref{tab:semantics} \\
Section~\ref{sec:calibration-learned} & Simulation Calibration, Learned Fusion, and Five-Budget Capture & Tables~\ref{tab:calibration}--\ref{tab:policy-capture-simultaneous} \\
Section~\ref{sec:psg-operational} & Held-Out Confirmation, Workload Robustness, and Operational Audits & Tables~\ref{tab:heldout-fixed}--\ref{tab:slot-breakeven} \\
Section~\ref{sec:ethics-governance} & Ethics and Data Governance Details & None \\
\bottomrule
\end{tabularx}
}
\vspace{6pt}

\section{Methodological Details and Exact Pairwise Accounting}
\label{sec:method-details}

\subsection{Evaluability Criteria and Resampling Settings}

A setting is evaluable when it contains at least 100 queue items, at least 20 AI
errors, at least 20 non-errors, and at least 95\% valid bootstrap replicates for
every required metric. Primary L1 and L2 estimands, fractional-tie
\(\operatorname{Capture}_b\) (defined for \(n_1=\sum_i E_i>0\) and
\(0<b\leq 1\) at observed boundary score \(\tau_b\) with \(|G_b|\geq 1\)), and
reader-weighted trace probabilities \(q_i^*\) follow Equations~(1)--(8) of the
main paper.

In the primary retrospective analyses, AUROC (Tables~\ref{tab:policy}--\ref{tab:coarsening}
and \ref{tab:reader-weights}) expands each item into its \(T=0\) and \(T=1\)
score states with weights \(1-q_i^*\) and \(q_i^*\) to compute the exact
conditional expectation over the observed reader roster in both the observed
sample and every bootstrap replicate. Because \(\operatorname{Capture}_b\)
(Tables~\ref{tab:policy-capture-pointwise}, \ref{tab:policy-capture-simultaneous},
and \ref{tab:reader-weights}) depends nonlinearly on the joint queue realization,
point estimates average 20,000 reader realizations, and each of 10,000
crossed-bootstrap replicates averages 64 inner realizations shared between
candidate and baseline queues. Pointwise 95\% percentile intervals are
accompanied by an empirical max-\(\lvert t\rvert\) simultaneous 95\% band across
the five prespecified budgets \(\{5,10,20,30,40\}\%\) within each contrast;
AUROC, policies, and settings remain pointwise. Two standalone diagnostic tables
(Tables~\ref{tab:semantics} and \ref{tab:logistic}) use case-resampling designs
detailed in their table captions.

\subsection{Alternative Policies and Exact Pairwise Accounting}

Writing \(T_i=T_{ir_i}\) for brevity under a sampled realization \(\mathbf r\),
alongside the prespecified fixed-additive policy
\(S_i^{\mathrm{add}}=U_i+T_i\) (Equation~(2) in the main paper), the three post
hoc training-free sensitivity policies are risk-first lexicographic ordering,
dissent-first lexicographic ordering, and equal-rank fusion,
\begin{align}
S_i^{\mathrm{risk}}&=\operatorname{lexrank}_i(\mathbf U,\mathbf T), \nonumber\\
S_i^{\mathrm{dissent}}&=\operatorname{lexrank}_i(\mathbf T,\mathbf U), \nonumber\\
S_i^{\mathrm{rank}}&=\rho_i(\mathbf U)+\rho_i(\mathbf T),
\end{align}
where, for \(n>1\),
\begin{equation}
\rho_i(\mathbf x)=
\frac{2|\{\ell:x_\ell<x_i\}|+|\{\ell:x_\ell=x_i\}|-1}{2(n-1)}.
\end{equation}
Summing the equivalent integer doubled-midrank numerators preserves exact
mathematical ties.

For an error item \(i\) and non-error item \(j\), let \(c(s_i,s_j)\) equal
\(1\), \(1/2\), or \(0\) according to whether \(s_i>s_j\), \(s_i=s_j\), or
\(s_i<s_j\) (Equation~(6) in the main paper). For fixed policies whose pairwise
ordering depends only on \((U_i,U_j)\) and the pair's trace states (including
fixed-additive, lexicographic rules, and equal-rank fusion on binary traces),
let \(q_i=|R_i|^{-1}\sum_{r\in R_i}T_{ir}\), \(p_i(1)=q_i\),
\(p_i(0)=1-q_i\), and
\begin{equation}
d_{ij}^{ab}=c\{S_i^\pi(a),S_j^\pi(b)\}-c(U_i,U_j),
\qquad w_{ij}^{ab}=p_i(a)p_j(b).
\end{equation}
With \(N=n_1n_0\), \([x]_+=\max(x,0)\), and
\(\mathcal P_\circ=\{(i,j):E_i=1,E_j=0,U_i\mathrel{\circ}U_j\}\) for
\(\circ\in\{=,<,>\}\), the four accounting components are
\begin{align}
G_\pi&=\frac{1}{N}\sum_{(i,j)\in\mathcal P_=}\sum_{a,b}
w_{ij}^{ab}[d_{ij}^{ab}]_+, \nonumber\\
L_\pi&=\frac{1}{N}\sum_{(i,j)\in\mathcal P_=}\sum_{a,b}
w_{ij}^{ab}[-d_{ij}^{ab}]_+, \nonumber\\
R_\pi&=\frac{1}{N}\sum_{(i,j)\in\mathcal P_<}\sum_{a,b}
w_{ij}^{ab}[d_{ij}^{ab}]_+, \nonumber\\
D_\pi&=\frac{1}{N}\sum_{(i,j)\in\mathcal P_>}\sum_{a,b}
w_{ij}^{ab}[-d_{ij}^{ab}]_+ ,
\end{align}
yielding the exact identity (Equation~(7) in the main paper)
\begin{equation}
\Delta_{\mathrm{L2}}^{\operatorname{AUROC}}(\pi)
=(G_\pi-L_\pi)+R_\pi-D_\pi .
\end{equation}
Here \(G_\pi-L_\pi\) is net tie resolution, \(R_\pi\) is misordering repair, and
\(D_\pi\) is correct-order disruption. Risk-first preserves every nontied
risk-only ordering, so \(R_\pi=D_\pi=0\).

\paragraph{Code and data availability.}
Evaluation code, preprocessing scripts, and de-identified PSG score tables for
the primary original AI-error analyses are publicly available via the
repository linked on the title page under non-commercial research and
non-redistribution terms. Upstream public retrospective datasets are obtained
directly from their original sources without redistribution, and secondary
diagnostic or breakdown analyses are reported in aggregate form.

\section{Policy Sensitivity and Queue Structure Diagnostics}
\label{sec:policy-structure}

Table~\ref{tab:policy} compares the prespecified fixed-additive policy against
three post hoc training-free alternatives across the five retrospective settings
(which represent three evidence units because the two Reverberi cohorts share
472 cases and the two Collab-CXR tasks share one reader study).
Table~\ref{tab:pairwise} gives the exact pairwise decomposition underlying
Figure~4 of the main paper.

\begin{table}[htbp]
\centering
\small
\setlength{\tabcolsep}{3.5pt}
\begin{tabular*}{\textwidth}{@{\extracolsep{\fill}}lrrrr@{}}
\toprule
Setting & Fixed-additive & Risk-first & Dissent-first & Equal-rank \\
\midrule
Reverberi expert
& \ci{+.0877}{+.0588}{+.1196}
& \ci{+.0891}{+.0604}{+.1204}
& \ci{+.0862}{+.0565}{+.1182}
& \ci{+.0877}{+.0588}{+.1196} \\
Reverberi non-expert
& \ci{+.0607}{+.0325}{+.0894}
& \ci{+.0625}{+.0353}{+.0902}
& \ci{+.0589}{+.0290}{+.0896}
& \ci{+.0607}{+.0325}{+.0894} \\
\addlinespace[3pt]
Fogliato
& \ci{-.0322}{-.0511}{-.0131}
& \ci{+.0002}{-.0003}{+.0006}
& \ci{-.0322}{-.0511}{-.0131}
& \ci{-.0165}{-.0307}{-.0023} \\
\addlinespace[3pt]
Collab-CXR airspace
& \ci{+.0066}{-.0130}{+.0274}
& \ci{+.0012}{+.0006}{+.0020}
& \ci{+.0066}{-.0130}{+.0275}
& \ci{+.0106}{-.0072}{+.0300} \\
Collab-CXR cardiomediastinal
& \ci{+.0138}{-.0163}{+.0466}
& \ci{+.0023}{+.0011}{+.0038}
& \ci{+.0138}{-.0163}{+.0466}
& \ci{+.0213}{-.0042}{+.0492} \\
\bottomrule
\end{tabular*}
\caption{Incumbent-queue policy sensitivity. Cells report reader-aware
\(\Delta\)AUROC [pointwise 95\% CI] relative to the incumbent risk-only queue.
Fixed-additive is prespecified; the remaining strategies are post hoc
sensitivities. Intervals are pointwise across strategies and settings.}
\label{tab:policy}
\end{table}

\begin{table}[htbp]
\centering
\small
\begin{tabular*}{\textwidth}{@{\extracolsep{\fill}}lrrrrrr@{}}
\toprule
Setting & Tied pairs & Tie net & Repair & Disruption & Exact net & Reader-aware net \\
\midrule
Reverberi expert
& 68.19\% & $+.0891$ & $+.0009$ & $.0024$ & $+.0877$
& \ci{+.0877}{+.0588}{+.1196} \\
Reverberi non-expert
& 68.19\% & $+.0625$ & $+.0019$ & $.0037$ & $+.0607$
& \ci{+.0607}{+.0325}{+.0894} \\
\addlinespace[3pt]
Fogliato
& 2.21\% & $+.0002$ & $+.0714$ & $.1038$ & $-.0322$
& \ci{-.0322}{-.0511}{-.0131} \\
\addlinespace[3pt]
Collab-CXR airspace
& 1.39\% & $+.0012$ & $+.0401$ & $.0347$ & $+.0066$
& \ci{+.0066}{-.0130}{+.0274} \\
Collab-CXR cardiomediastinal
& 1.54\% & $+.0023$ & $+.0580$ & $.0465$ & $+.0138$
& \ci{+.0138}{-.0163}{+.0466} \\
\bottomrule
\end{tabular*}
\caption{Exact pairwise decomposition of fixed-additive \(\Delta\)AUROC in the
five retrospective settings. Net \(\Delta\)AUROC equals tie-resolution net plus
repair gain minus disruption loss (component entries round independently to four
decimal places). The held-out PSG decomposition appears in
Section~\ref{sec:psg-operational}.}
\label{tab:pairwise}
\end{table}

To examine how incumbent risk granularity shapes tie opportunities and headroom,
Table~\ref{tab:coarsening} applies outcome-blind equal-width discretization to
the continuous risk scores while holding all traces, policies, and resampling
fixed. Although coarsening to \(K=2\) raises several policy-specific increments
relative to the equally coarsened baseline, every \(K=2+\)trace queue remains
below the original granular risk queue (.0425 lower AUROC in Fogliato, .0379 in
CXR airspace, and .0317 in CXR cardiomediastinal), confirming that adoption must
compare against the granular incumbent queue.

\begin{table}[htbp]
\centering
\footnotesize
\setlength{\tabcolsep}{2.5pt}
\begin{tabular*}{\textwidth}{@{\extracolsep{\fill}}lrrrrrr@{}}
\toprule
\(K\) & Levels & Risk AUROC & Fixed-additive & Risk-first & Dissent-first & Equal-rank \\
\midrule
\multicolumn{7}{@{}l}{\textit{Fogliato}} \\
2 & 2 & .5635 & \ci{+.0052}{-.0115}{+.0216}
& \ci{+.0142}{-.0006}{+.0288}
& \ci{-.0039}{-.0234}{+.0152}
& \ci{+.0052}{-.0115}{+.0216} \\
4 & 4 & .6009 & \ci{-.0221}{-.0418}{-.0032}
& \ci{+.0054}{-.0021}{+.0128}
& \ci{-.0227}{-.0425}{-.0036}
& \ci{-.0113}{-.0280}{+.0050} \\
8 & 8 & .6147 & \ci{-.0292}{-.0491}{-.0099}
& \ci{+.0025}{-.0013}{+.0062}
& \ci{-.0292}{-.0491}{-.0099}
& \ci{-.0136}{-.0282}{+.0006} \\
16 & 15 & .6188 & \ci{-.0313}{-.0511}{-.0122}
& \ci{+.0010}{-.0009}{+.0029}
& \ci{-.0313}{-.0511}{-.0122}
& \ci{-.0163}{-.0312}{-.0018} \\
32 & 29 & .6194 & \ci{-.0317}{-.0514}{-.0128}
& \ci{+.0007}{-.0004}{+.0017}
& \ci{-.0317}{-.0514}{-.0128}
& \ci{-.0160}{-.0306}{-.0021} \\
Original & 66 & .6202 & \ci{-.0322}{-.0511}{-.0131}
& \ci{+.0002}{-.0003}{+.0006}
& \ci{-.0322}{-.0511}{-.0131}
& \ci{-.0165}{-.0307}{-.0023} \\
\addlinespace[4pt]
\multicolumn{7}{@{}l}{\textit{Collab-CXR airspace opacity}} \\
2 & 2 & .7313 & \ci{+.0494}{+.0319}{+.0680}
& \ci{+.0520}{+.0357}{+.0691}
& \ci{+.0469}{+.0272}{+.0677}
& \ci{+.0494}{+.0319}{+.0680} \\
4 & 4 & .7932 & \ci{+.0183}{-.0013}{+.0392}
& \ci{+.0205}{+.0128}{+.0285}
& \ci{+.0178}{-.0021}{+.0391}
& \ci{+.0226}{+.0056}{+.0408} \\
8 & 8 & .8147 & \ci{+.0092}{-.0112}{+.0305}
& \ci{+.0094}{+.0055}{+.0136}
& \ci{+.0091}{-.0113}{+.0305}
& \ci{+.0134}{-.0051}{+.0328} \\
16 & 15 & .8184 & \ci{+.0075}{-.0131}{+.0292}
& \ci{+.0049}{+.0028}{+.0072}
& \ci{+.0075}{-.0131}{+.0292}
& \ci{+.0114}{-.0074}{+.0315} \\
32 & 29 & .8218 & \ci{+.0063}{-.0138}{+.0275}
& \ci{+.0024}{+.0013}{+.0037}
& \ci{+.0063}{-.0138}{+.0275}
& \ci{+.0104}{-.0078}{+.0301} \\
Original & 55 & .8212 & \ci{+.0066}{-.0130}{+.0274}
& \ci{+.0012}{+.0006}{+.0020}
& \ci{+.0066}{-.0130}{+.0275}
& \ci{+.0106}{-.0072}{+.0300} \\
\addlinespace[4pt]
\multicolumn{7}{@{}l}{\textit{Collab-CXR cardiomediastinal abnormality}} \\
2 & 2 & .7053 & \ci{+.0733}{+.0352}{+.1138}
& \ci{+.0761}{+.0464}{+.1080}
& \ci{+.0705}{+.0234}{+.1196}
& \ci{+.0733}{+.0352}{+.1138} \\
4 & 4 & .7849 & \ci{+.0307}{-.0033}{+.0682}
& \ci{+.0319}{+.0188}{+.0463}
& \ci{+.0295}{-.0055}{+.0680}
& \ci{+.0361}{+.0063}{+.0691} \\
8 & 8 & .8124 & \ci{+.0154}{-.0165}{+.0504}
& \ci{+.0152}{+.0083}{+.0235}
& \ci{+.0153}{-.0165}{+.0504}
& \ci{+.0225}{-.0038}{+.0518} \\
16 & 16 & .8168 & \ci{+.0125}{-.0182}{+.0454}
& \ci{+.0073}{+.0038}{+.0115}
& \ci{+.0125}{-.0182}{+.0454}
& \ci{+.0214}{-.0044}{+.0490} \\
32 & 30 & .8136 & \ci{+.0134}{-.0177}{+.0464}
& \ci{+.0044}{+.0022}{+.0071}
& \ci{+.0134}{-.0177}{+.0464}
& \ci{+.0215}{-.0047}{+.0497} \\
Original & 48 & .8131 & \ci{+.0138}{-.0163}{+.0466}
& \ci{+.0023}{+.0011}{+.0038}
& \ci{+.0138}{-.0163}{+.0466}
& \ci{+.0213}{-.0042}{+.0492} \\
\bottomrule
\end{tabular*}
\caption{Post hoc outcome-blind risk-coarsening sensitivity. Policy cells report
\(\Delta\)AUROC [pointwise 95\% CI] relative to the risk-only queue in the same
row. \(K\) is the requested number of equal-width bins; observed levels may be
fewer when bins are empty. Reverberi is omitted because its original risk score
already has two levels.}
\label{tab:coarsening}
\end{table}

\begin{figure}[htbp]
\centering
\includegraphics[width=.76\textwidth]{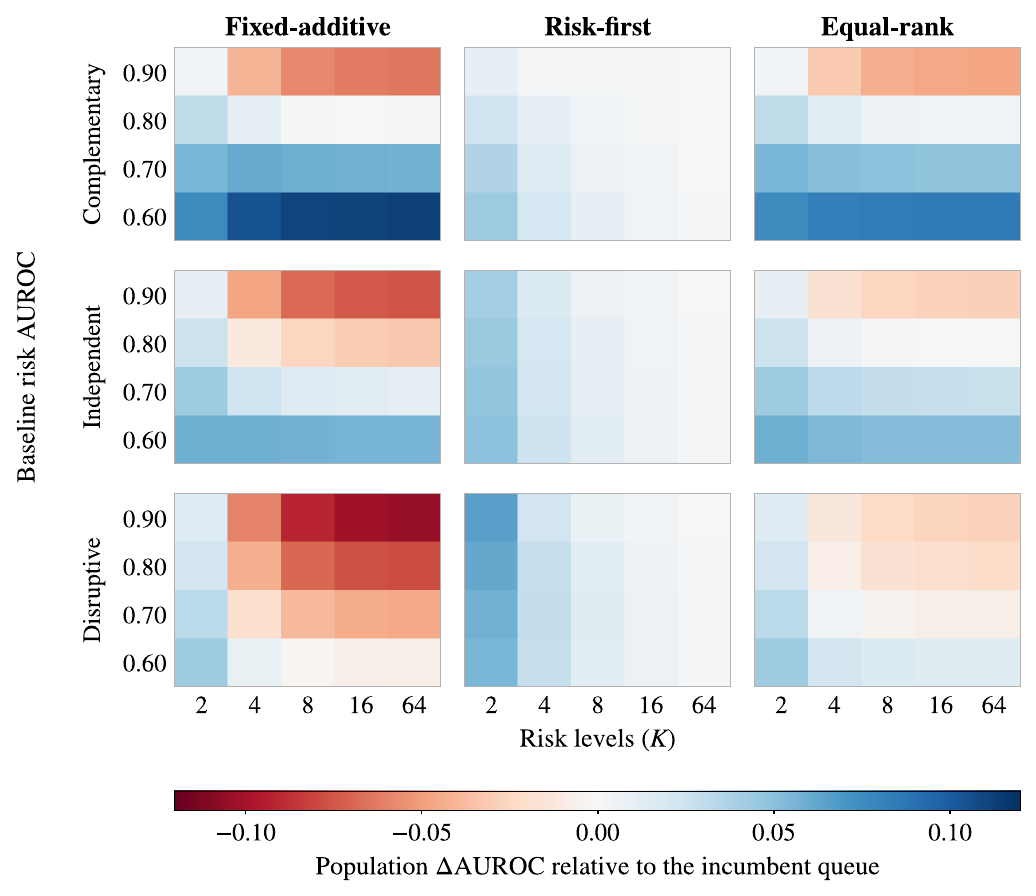}
\caption{Post hoc controlled queue-geometry phase diagram at fixed marginal L1
\(\Delta\)AUROC \(=+.10\). Panels vary baseline AUROC (vertical axis, 0.60 to
0.90), risk levels \(K\) (horizontal axis), within-outcome trace--risk ordering
(rows), and fusion policy (columns); color shows population \(\Delta\)AUROC
relative to the incumbent queue (blue positive, red negative).}
\label{fig:geometry}
\end{figure}

Figure~\ref{fig:geometry} illustrates controlled queue-geometry phase behavior
when marginal L1 \(\Delta\)AUROC is held fixed at \(+.10\), showing population
L2 \(\Delta\)AUROC sign reversals across baseline discrimination, risk levels,
within-outcome trace--risk ordering, and policy (132 positive and 48 negative
cells in this slice). Across the full 540-cell numerical geometry grid spanning
four baseline AUROC levels, five risk granularities, three trace strengths,
three trace--risk orderings, and three policies, \(\Delta\)Capture@20 exhibits
analogous sign reversals (90 positive and 90 negative cells in the \(+.10\) L1
slice), confirming that whole-queue AUROC gains need not guarantee fixed-budget
capture gains.

\FloatBarrier

\section{Dataset Attrition, Trace Semantics, and Reader Support}
\label{sec:data-trace-audits}

In Reverberi \citep{reverberi2022collaboration}, the expert (10 readers) and
non-expert (11 readers) cohorts are fully crossed over 472 shared colonoscopy
cases (4,720 and 5,192 case--reader traces, respectively); definite post-AI
diagnostic opposition defines \(T_{ir}=1\), whereas uncertain responses map to
zero. In Fogliato \citep{fogliato2021impact}, the primary cohort comprises the
1,983 complete unanchored second-part rearrest-prediction cases evaluated by at
least two post-AI lay participants (5,753 traces across 271 participants; median
3, range 2--9 readers per case). Relaxing this outcome-blind minimum-reader
threshold to at least one reader expands the cohort to 3,005 cases (1,007 AI
errors) while leaving both L1 (\(\Delta\)AUROC \(+.0258\) \([+.0093,\,+.0425]\))
and fixed-additive L2 (\(\Delta\)AUROC \(-.0315\) \([-.0475,\,-.0156]\);
\(\Delta\)Capture@20 \(-1.18\) \([-3.45,\,+1.03]\) pp) essentially unchanged.

In Collab-CXR \citep{moehring2025collabcxr}, a post-AI trace equals one only
when the radiologist's post-AI probability lies strictly on the opposite side of
0.5 from the AI probability \(p_i\); responses equal to 0.5 map to zero.
Outcome-blind filtering removes warm-up items, reference readers, excluded
pathologies, missing AI prediction probabilities, undefined AI directions
(\(p_i=0.5\)), and duplicate case--reader records in that fixed sequence
(Table~\ref{tab:attrition}), yielding 8,376 traces for airspace opacity (319
cases, 47 errors) and 8,500 traces for cardiomediastinal abnormality (324 cases,
34 errors) across 227 radiologists (median 26, interquartile range 23--29, range
14--43 readers per case).

\begin{table}[htbp]
\centering
\small
\begin{tabularx}{\textwidth}{@{}>{\raggedright\arraybackslash}Xrr@{}}
\toprule
Filtering stage and rule & Retained & Removed \\
\midrule
Post-AI pathology records after structural exclusions (warm-up, reference readers, and excluded pathologies). & 83,840 & n/a \\
\addlinespace[4pt]
Required-field completeness (all missingness occurred in AI prediction probability \(p_i\)). & 20,960 & 62,880 \\
\addlinespace[4pt]
Defined AI direction (records with \(p_i=0.5\) excluded by the outcome-blind threshold rule). & 20,805 & 155 \\
\addlinespace[4pt]
Unique reader--patient--pathology record (earliest session retained). & 16,876 & 3,929 \\
\addlinespace[4pt]
Pathology support (two pathologies meet minimum evaluability criteria). & 16,876 & n/a \\
\bottomrule
\end{tabularx}
\caption{Collab-CXR outcome-blind record attrition. Counts at every stage are
reader--patient--pathology records rather than unique patients; the 62,880
records missing AI prediction probability cannot define AI advice or routing
risk. The final 16,876 traces comprise 319 cases (47 AI errors) for airspace
opacity and 324 cases (34 AI errors) for cardiomediastinal abnormality.
Reference outcomes were used solely to define AI error and evaluability, not for
filtering, risk construction, or trace semantics.}
\label{tab:attrition}
\end{table}

Table~\ref{tab:semantics} evaluates alternative post-AI trace codings within
Reverberi. Uncertainty alone carries negligible error signal (AUROC .507 for
experts and .506 for non-experts), and adding uncertainty to definite opposition
changes AUROC minimally, whereas retaining continuous signed response strength
increases standalone AUROC to .707 and .656. Definite opposition therefore
retains a clean, cross-dataset binary definition while avoiding uninformative
uncertainty noise.

\begin{table}[htbp]
\centering
\small
\begin{tabular*}{.76\textwidth}{@{\extracolsep{\fill}}lrr@{}}
\toprule
Post-AI trace & Expert & Non-expert \\
\midrule
Definite opposition & \ci{.635}{.579}{.691} & \ci{.601}{.546}{.657} \\
Any discordance & \ci{.642}{.585}{.700} & \ci{.607}{.551}{.664} \\
Uncertainty only & \ci{.507}{.491}{.530} & \ci{.506}{.490}{.529} \\
Continuous opposition & \ci{.707}{.637}{.773} & \ci{.656}{.586}{.723} \\
\bottomrule
\end{tabular*}
\caption{Reverberi trace-semantics sensitivity. Cells report AI-error AUROC
[pointwise 95\% CI], not \(\Delta\)AUROC, estimated via a case-resampling
bootstrap drawing one observed reader per resampled case (rather than the
primary crossed-reader Exp(1) weighting). Definite opposition is the primary
binary trace; continuous opposition retains signed response strength.}
\label{tab:semantics}
\end{table}

\FloatBarrier

\section{Simulation Calibration, Learned Fusion, and Five-Budget Capture}
\label{sec:calibration-learned}

Table~\ref{tab:calibration} reports semisynthetic calibration of the crossed
bootstrap and operating characteristics of the five-budget evidence rule across
three queue topologies (coarse fully crossed, granular sparse, and granular
dense) and three signal regimes (null, benefit, and harm; 200 independent
datasets per cell). Under null L1, false directional classifications (benefit,
full harm, or negative discrimination) occurred in .045 (4.5\%), .000 (0.0\%),
and .010 (1.0\%) of datasets across the three topologies, matching the 4.5\%
upper bound reported in the main text, and no wrong-direction classification
occurred under the benefit or harm regimes. Under unit-weight fixed addition, an
uninformative trace has negative true L2 effect because noise disrupts the
incumbent ordering; the corresponding harm and negative-discrimination rates
under null L2 therefore reflect negative-effect detection rather than null false
positives. Granular-dense L2 exhibits the primary power limitation (.610 under
the pointwise rule, or .195 under the stricter simultaneous-band criterion).

\begin{table}[htbp]
\centering
\small
\begin{tabular*}{\textwidth}{@{\extracolsep{\fill}}lllrrrrrr@{}}
\toprule
& & & \multicolumn{3}{c}{Interval coverage} & \multicolumn{3}{c}{Classification rates} \\
\cmidrule(lr){4-6}\cmidrule(lr){7-9}
Topology & Signal & Contrast & AUROC & Cap@20 & Joint & Benefit & Harm & Neg.\ discr. \\
\midrule
Coarse crossed  & Null    & L1 & .955  & .960  & .960  & .025  & .015  & .005 \\
Coarse crossed  & Null    & L2 & .920  & .965  & .970  & .000  & .325  & .350 \\
Coarse crossed  & Benefit & L1 & .945  & .955  & .905  & 1.000 & .000  & .000 \\
Coarse crossed  & Benefit & L2 & .970  & .985  & .975  & 1.000 & .000  & .000 \\
Coarse crossed  & Harm    & L1 & .965  & .960  & .965  & .000  & 1.000 & .000 \\
Coarse crossed  & Harm    & L2 & .960  & .980  & .975  & .000  & 1.000 & .000 \\
\addlinespace[4pt]
Granular sparse & Null    & L1 & 1.000 & 1.000 & 1.000 & .000  & .000  & .000 \\
Granular sparse & Null    & L2 & .975  & .940  & .960  & .000  & 1.000 & .000 \\
Granular sparse & Benefit & L1 & .975  & .975  & .995  & 1.000 & .000  & .000 \\
Granular sparse & Benefit & L2 & .970  & .945  & .975  & 1.000 & .000  & .000 \\
Granular sparse & Harm    & L1 & .995  & 1.000 & 1.000 & .000  & 1.000 & .000 \\
Granular sparse & Harm    & L2 & .975  & .970  & .985  & .000  & 1.000 & .000 \\
\addlinespace[4pt]
Granular dense  & Null    & L1 & .985  & .995  & 1.000 & .000  & .005  & .005 \\
Granular dense  & Null    & L2 & .965  & .955  & .940  & .000  & .925  & .075 \\
Granular dense  & Benefit & L1 & .995  & .985  & .990  & 1.000 & .000  & .000 \\
Granular dense  & Benefit & L2 & .960  & .970  & .955  & .610  & .000  & .000 \\
Granular dense  & Harm    & L1 & 1.000 & 1.000 & 1.000 & .000  & 1.000 & .000 \\
Granular dense  & Harm    & L2 & .965  & .950  & .930  & .000  & 1.000 & .000 \\
\bottomrule
\end{tabular*}
\caption{Semisynthetic interval calibration and evidence-classification
operating characteristics across 200 independent simulation replicates per
topology--signal cell. L1 compares trace against random ranking; L2 compares
fixed-additive against risk alone. Minimum AUROC, Capture@20, and five-budget
joint coverage were .920, .940, and .905; maximum absolute AUROC and Capture@20
bias were .0030 and .0257. Benefit and full harm require directional pointwise
AUROC and at least three directional pointwise Capture intervals; negative
discrimination requires a negative AUROC interval without full harm.}
\label{tab:calibration}
\end{table}

To test whether setting-specific learned weights overturn the retrospective
findings, Table~\ref{tab:logistic} evaluates 5-fold case-level cross-fitted
ridge logistic fusion. Learned fusion fails to achieve complete positive L2
support in any of the five settings, confirming that informative dissent without
queue gains in Fogliato and Collab-CXR is not merely an artifact of unit-weight
fixed addition.

\begin{table}[htbp]
\centering
\small
\begin{tabular*}{.76\textwidth}{@{\extracolsep{\fill}}lrr@{}}
\toprule
Setting & L2 \(\Delta\)AUROC & Positive budgets \\
\midrule
Rev. expert & \ci{+.0555}{-.0077}{+.0938} & 3/5 \\
Rev. non-expert & \ci{+.0287}{-.0383}{+.0640} & 1/5 \\
Fogliato & \ci{-.0038}{-.0161}{-.0001} & 0/5 \\
CXR airspace & \ci{+.0004}{-.0467}{+.0288} & 0/5 \\
CXR cardiomed. & \ci{-.0302}{-.1713}{+.0210} & 0/5 \\
\bottomrule
\end{tabular*}
\caption{Learned-fusion sensitivity using 5-fold case-level cross-fitted ridge
logistic regression,
\(S_i=\operatorname{logistic}(\beta_0^{(-f)}+\beta_U^{(-f)}U_i+\beta_T^{(-f)}T_i)\),
where \(f\) indexes case \(i\)'s held-out fold, the intercept is unpenalized,
slope coefficients use ridge penalty \(\lambda=1\), and folds with fewer than
20 training cases or one outcome class fall back to \(U_i\). Point estimates
average 5,000 single-reader draws per case and intervals use 10,000 case-only
bootstrap replicates. Positive budgets counts prespecified budgets with a
strictly positive pointwise 95\% Capture lower bound; complete positive L2
support was reached in 0/5 settings.}
\label{tab:logistic}
\end{table}

Tables~\ref{tab:policy-capture-pointwise} and
\ref{tab:policy-capture-simultaneous} complete the \(5\times 4\times 5=100\)
setting-by-policy-by-budget Capture sensitivity grid relative to the incumbent
risk-only queue. Across both Reverberi cohorts, all four training-free policies
retain strictly positive pointwise intervals and simultaneous-band lower bounds
at every budget. In Fogliato, fixed-additive and dissent-first are negative only
at 40\% capacity, equal-rank exhibits negative AUROC without negative Capture
support, and risk-first remains inconclusive. Neither Collab-CXR pathology
achieves a strictly positive pointwise Capture lower bound at any budget under
any policy.

\begin{table}[htbp]
\centering
\small
\renewcommand{\arraystretch}{1.04}
\setlength{\tabcolsep}{3.5pt}
\begin{tabular*}{\textwidth}{@{\extracolsep{\fill}}lrrrr@{}}
\toprule
Budget & Fixed-additive & Risk-first & Dissent-first & Equal-rank \\
\midrule
\multicolumn{5}{@{}l}{\textit{Reverberi expert}} \\
5\%  & \ci{+9.48}{+6.46}{+13.07}  & \ci{+9.48}{+6.46}{+13.07}  & \ci{+9.48}{+6.46}{+13.07}  & \ci{+9.48}{+6.46}{+13.07} \\
10\% & \ci{+18.56}{+12.60}{+24.81} & \ci{+18.57}{+12.60}{+24.81} & \ci{+18.50}{+12.48}{+24.77} & \ci{+18.56}{+12.60}{+24.81} \\
20\% & \ci{+17.29}{+11.60}{+23.71} & \ci{+17.34}{+11.64}{+23.75} & \ci{+16.95}{+11.13}{+23.42} & \ci{+17.29}{+11.60}{+23.71} \\
30\% & \ci{+14.02}{+9.34}{+19.29}  & \ci{+14.14}{+9.46}{+19.37}  & \ci{+13.75}{+8.96}{+19.10}  & \ci{+14.02}{+9.34}{+19.29} \\
40\% & \ci{+10.76}{+7.06}{+14.90}  & \ci{+10.94}{+7.25}{+15.04}  & \ci{+10.55}{+6.75}{+14.72}  & \ci{+10.76}{+7.06}{+14.90} \\
\addlinespace[4pt]
\multicolumn{5}{@{}l}{\textit{Reverberi non-expert}} \\
5\%  & \ci{+5.69}{+3.21}{+8.53}   & \ci{+5.69}{+3.21}{+8.53}   & \ci{+5.69}{+3.21}{+8.53}   & \ci{+5.69}{+3.21}{+8.53} \\
10\% & \ci{+11.37}{+6.36}{+16.91} & \ci{+11.37}{+6.36}{+16.91} & \ci{+11.36}{+6.35}{+16.85} & \ci{+11.37}{+6.36}{+16.91} \\
20\% & \ci{+12.27}{+6.86}{+18.02} & \ci{+12.33}{+6.94}{+18.06} & \ci{+11.84}{+6.14}{+17.81} & \ci{+12.27}{+6.86}{+18.02} \\
30\% & \ci{+9.92}{+5.48}{+14.64}  & \ci{+10.05}{+5.65}{+14.73} & \ci{+9.57}{+4.85}{+14.52}  & \ci{+9.92}{+5.48}{+14.64} \\
40\% & \ci{+7.56}{+4.03}{+11.30}  & \ci{+7.78}{+4.35}{+11.44}  & \ci{+7.29}{+3.49}{+11.32}  & \ci{+7.56}{+4.03}{+11.30} \\
\addlinespace[4pt]
\multicolumn{5}{@{}l}{\textit{Fogliato}} \\
5\%  & \ci{-0.12}{-1.23}{+1.02} & \ci{+0.00}{-0.18}{+0.24} & \ci{-0.12}{-1.23}{+1.02} & \ci{-0.12}{-1.23}{+1.02} \\
10\% & \ci{-0.18}{-2.06}{+1.70} & \ci{+0.08}{-0.35}{+0.48} & \ci{-0.18}{-2.06}{+1.71} & \ci{-0.18}{-2.06}{+1.71} \\
20\% & \ci{-1.21}{-3.99}{+1.64} & \ci{+0.01}{-0.23}{+0.25} & \ci{-1.21}{-3.99}{+1.64} & \ci{-1.18}{-3.96}{+1.65} \\
30\% & \ci{-3.39}{-6.97}{+0.14} & \ci{+0.10}{-0.12}{+0.42} & \ci{-3.39}{-6.97}{+0.14} & \ci{+0.30}{-2.59}{+2.94} \\
40\% & \ci{-4.61}{-8.21}{-1.22} & \ci{-0.19}{-0.47}{+0.19} & \ci{-4.61}{-8.21}{-1.22} & \ci{-0.93}{-3.74}{+1.76} \\
\addlinespace[4pt]
\multicolumn{5}{@{}l}{\textit{Collab-CXR airspace opacity}} \\
5\%  & \ci{+0.12}{-5.98}{+6.26}  & \ci{+0.40}{-0.38}{+1.30} & \ci{+0.15}{-5.93}{+6.27}  & \ci{+0.15}{-5.93}{+6.27} \\
10\% & \ci{-1.21}{-10.87}{+7.71} & \ci{+0.49}{-0.05}{+1.10} & \ci{-1.23}{-10.87}{+7.71} & \ci{-1.19}{-10.66}{+7.79} \\
20\% & \ci{-0.63}{-10.76}{+9.08} & \ci{+0.09}{-0.33}{+0.75} & \ci{-0.63}{-10.76}{+9.08} & \ci{+0.96}{-7.97}{+10.59} \\
30\% & \ci{+5.68}{-0.69}{+12.12} & \ci{+0.27}{-0.03}{+1.67} & \ci{+5.68}{-0.69}{+12.12} & \ci{+5.85}{-0.26}{+12.26} \\
40\% & \ci{+1.23}{-5.42}{+7.20}  & \ci{+0.04}{-0.10}{+1.07} & \ci{+1.23}{-5.42}{+7.20}  & \ci{+1.69}{-4.99}{+7.38} \\
\addlinespace[4pt]
\multicolumn{5}{@{}l}{\textit{Collab-CXR cardiomediastinal}} \\
5\%  & \ci{+9.36}{-1.44}{+18.08}  & \ci{+0.12}{+0.00}{+1.88} & \ci{+9.35}{-1.44}{+18.08}  & \ci{+9.35}{-1.44}{+18.08} \\
10\% & \ci{+2.69}{-8.00}{+16.62}  & \ci{+0.00}{-0.15}{+0.74} & \ci{+2.68}{-8.00}{+16.59}  & \ci{+2.68}{-8.00}{+16.59} \\
20\% & \ci{-0.97}{-15.74}{+13.61} & \ci{+0.00}{-0.15}{+2.07} & \ci{-0.97}{-15.74}{+13.61} & \ci{+3.17}{-9.76}{+15.96} \\
30\% & \ci{-2.39}{-13.03}{+8.22}  & \ci{+0.00}{+0.00}{+2.00} & \ci{-2.39}{-13.03}{+8.22}  & \ci{-0.29}{-10.03}{+9.75} \\
40\% & \ci{+4.32}{-3.86}{+11.01}  & \ci{+0.51}{+0.00}{+1.93} & \ci{+4.32}{-3.86}{+11.01}  & \ci{+5.16}{-2.12}{+11.55} \\
\bottomrule
\end{tabular*}
\caption{Complete five-budget policy sensitivity for incremental error capture. Rows are budgets and columns are policies. Each cell reports $\Delta$Capture followed by its pointwise 95\% interval [lower, upper], all in percentage points relative to the incumbent risk-only queue. This is a post hoc sensitivity analysis; fixed-additive remains the primary policy.}
\label{tab:policy-capture-pointwise}
\end{table}

\begin{table}[htbp]
\centering
\small
\renewcommand{\arraystretch}{1.04}
\begin{tabular*}{\textwidth}{@{\extracolsep{\fill}}lrrrr@{}}
\toprule
Budget & Fixed-additive & Risk-first & Dissent-first & Equal-rank \\
\midrule
\multicolumn{5}{@{}l}{\textit{Reverberi expert}} \\
5\%  & $[+5.71,\,+13.25]$  & $[+5.70,\,+13.25]$  & $[+5.71,\,+13.24]$  & $[+5.71,\,+13.25]$ \\
10\% & $[+11.58,\,+25.55]$ & $[+11.58,\,+25.55]$ & $[+11.52,\,+25.48]$ & $[+11.58,\,+25.55]$ \\
20\% & $[+10.41,\,+24.16]$ & $[+10.48,\,+24.21]$ & $[+10.00,\,+23.91]$ & $[+10.41,\,+24.16]$ \\
30\% & $[+8.37,\,+19.68]$  & $[+8.52,\,+19.76]$  & $[+8.02,\,+19.48]$  & $[+8.37,\,+19.68]$ \\
40\% & $[+6.30,\,+15.22]$  & $[+6.53,\,+15.34]$  & $[+6.02,\,+15.08]$  & $[+6.30,\,+15.22]$ \\
\addlinespace[4pt]
\multicolumn{5}{@{}l}{\textit{Reverberi non-expert}} \\
5\%  & $[+2.76,\,+8.62]$  & $[+2.78,\,+8.61]$  & $[+2.74,\,+8.65]$  & $[+2.76,\,+8.62]$ \\
10\% & $[+5.59,\,+17.15]$ & $[+5.63,\,+17.11]$ & $[+5.54,\,+17.19]$ & $[+5.59,\,+17.15]$ \\
20\% & $[+6.04,\,+18.50]$ & $[+6.15,\,+18.51]$ & $[+5.27,\,+18.42]$ & $[+6.04,\,+18.50]$ \\
30\% & $[+4.78,\,+15.05]$ & $[+5.00,\,+15.10]$ & $[+4.10,\,+15.04]$ & $[+4.78,\,+15.05]$ \\
40\% & $[+3.49,\,+11.64]$ & $[+3.84,\,+11.71]$ & $[+2.90,\,+11.68]$ & $[+3.49,\,+11.64]$ \\
\addlinespace[4pt]
\multicolumn{5}{@{}l}{\textit{Fogliato}} \\
5\%  & $[-1.57,\,+1.34]$ & $[-0.30,\,+0.31]$ & $[-1.57,\,+1.34]$ & $[-1.58,\,+1.34]$ \\
10\% & $[-2.62,\,+2.25]$ & $[-0.55,\,+0.71]$ & $[-2.62,\,+2.26]$ & $[-2.63,\,+2.27]$ \\
20\% & $[-4.87,\,+2.46]$ & $[-0.33,\,+0.35]$ & $[-4.87,\,+2.46]$ & $[-4.84,\,+2.48]$ \\
30\% & $[-7.99,\,+1.21]$ & $[-0.33,\,+0.54]$ & $[-7.99,\,+1.21]$ & $[-3.31,\,+3.91]$ \\
40\% & $[-9.15,\,-0.07]$ & $[-0.70,\,+0.33]$ & $[-9.15,\,-0.07]$ & $[-4.52,\,+2.66]$ \\
\addlinespace[4pt]
\multicolumn{5}{@{}l}{\textit{Collab-CXR airspace opacity}} \\
5\%  & $[-7.99,\,+8.24]$   & $[-1.15,\,+1.95]$ & $[-7.94,\,+8.25]$   & $[-7.94,\,+8.25]$ \\
10\% & $[-13.74,\,+11.32]$ & $[-0.71,\,+1.70]$ & $[-13.74,\,+11.29]$ & $[-13.65,\,+11.27]$ \\
20\% & $[-13.94,\,+12.69]$ & $[-0.85,\,+1.04]$ & $[-13.92,\,+12.67]$ & $[-11.44,\,+13.36]$ \\
30\% & $[-2.85,\,+14.21]$  & $[-1.56,\,+2.11]$ & $[-2.84,\,+14.20]$  & $[-2.42,\,+14.12]$ \\
40\% & $[-7.14,\,+9.59]$   & $[-1.09,\,+1.16]$ & $[-7.12,\,+9.58]$   & $[-6.45,\,+9.83]$ \\
\addlinespace[4pt]
\multicolumn{5}{@{}l}{\textit{Collab-CXR cardiomediastinal}} \\
5\%  & $[-3.72,\,+22.44]$  & $[-2.07,\,+2.31]$ & $[-3.72,\,+22.42]$  & $[-3.67,\,+22.36]$ \\
10\% & $[-13.82,\,+19.20]$ & $[-0.94,\,+0.94]$ & $[-13.82,\,+19.18]$ & $[-13.75,\,+19.11]$ \\
20\% & $[-20.80,\,+18.85]$ & $[-2.40,\,+2.40]$ & $[-20.79,\,+18.84]$ & $[-14.24,\,+20.58]$ \\
30\% & $[-16.70,\,+11.93]$ & $[-2.29,\,+2.29]$ & $[-16.70,\,+11.92]$ & $[-13.35,\,+12.78]$ \\
40\% & $[-5.46,\,+14.11]$  & $[-1.64,\,+2.66]$ & $[-5.46,\,+14.10]$  & $[-3.76,\,+14.08]$ \\
\bottomrule
\end{tabular*}
\caption{Five-budget simultaneous 95\% bands for the policy Capture contrasts in Table~\ref{tab:policy-capture-pointwise}. Cells give lower and upper endpoints in percentage points. Each max-$|t|$ band covers the five budgets within one setting--policy contrast; it does not adjust across policies or settings.}
\label{tab:policy-capture-simultaneous}
\end{table}

\FloatBarrier

\section{Held-Out Confirmation, Workload Robustness, and Operational Audits}
\label{sec:psg-operational}

\subsection{Complete Five-Budget Held-Out PSG Confirmation}

Table~\ref{tab:heldout-fixed} reports all five prespecified audit budgets for
the held-out single-center inpatient PSG cohort (164,779 30-second epochs across
169 records and 21 pseudonymized technicians, evaluated with 10,000 two-stage
technician--record bootstrap replicates). Every budget has strictly positive
pointwise and simultaneous lower bounds. The exact pairwise AUROC decomposition
is net tie resolution \(+.0098\), nontied repair \(+.0286\), and disruption
\(.0118\), yielding net L2 \(\Delta\)AUROC \(+.0267\). Because each record maps
to one technician, individual identity and case mix remain inseparable, making
cross-site and temporal transport distinct external targets.

\begin{table}[htbp]
\centering
\small
\begin{tabular*}{.82\textwidth}{@{\extracolsep{\fill}}lrr@{}}
\toprule
Metric & Estimate [pointwise 95\% CI] & Simultaneous 95\% band \\
\midrule
L1 \(\Delta\)AUROC & \ci{+.1206}{.0922}{.1550} & n/a \\
L2 \(\Delta\)AUROC & \ci{+.0267}{.0131}{.0423} & n/a \\
\addlinespace[3pt]
L2 \(\Delta\)Capture@5, pp & \ci{+3.04}{1.40}{4.44} & $[1.19,\,4.88]$ \\
L2 \(\Delta\)Capture@10, pp & \ci{+4.58}{1.08}{8.24} & $[.16,\,9.01]$ \\
L2 \(\Delta\)Capture@20, pp & \ci{+3.96}{1.55}{6.94} & $[.65,\,7.28]$ \\
L2 \(\Delta\)Capture@30, pp & \ci{+3.56}{1.85}{5.45} & $[1.34,\,5.77]$ \\
L2 \(\Delta\)Capture@40, pp & \ci{+3.07}{1.68}{4.77} & $[1.18,\,4.97]$ \\
\bottomrule
\end{tabular*}
\caption{Held-out inpatient PSG fixed-policy confirmation. Queue items are
30-second epochs; risk-only AUROC is .7374 and fixed-additive AUROC is .7641.
Simultaneous 95\% bands jointly cover the five budgets within the L2 contrast
under the two-stage technician--record bootstrap.}
\label{tab:heldout-fixed}
\end{table}

\subsection{Reader-Weighting and Skill-Mix Sensitivity in Reverberi}
\label{sec:reader-weights}

To test sensitivity to unequal reader workloads and skill mix under the
fixed-additive policy \(S=U+T\), we halved and doubled each reader's sampling
weight one reader at a time within the 10-reader expert pool (20 runs) and the
11-reader non-expert pool (22 runs), and also varied the expert-to-non-expert
sampling ratio across 0.25, 0.5, 1, 2, and 4 in the pooled 21-reader set
(Table~\ref{tab:reader-weights}). Across all 42 unequal-workload runs, every L2
\(\Delta\)AUROC and five-budget \(\Delta\)Capture 95\% interval stayed strictly
above zero, with maximum deviations from uniform weighting under .0047 in AUROC
(.0046 expert, .0033 non-expert) and under .93 pp across all five Capture
budgets (.93 pp expert, .78 pp non-expert; at 20\% capacity, maximum shifts
were .93 and .65 pp, Table~\ref{tab:reader-weights}). In the combined 21-reader pool, gains rose monotonically with
expert weight and remained strictly positive across all five weighting schemes.

\begin{table}[htbp]
\centering
\footnotesize
\setlength{\tabcolsep}{2.5pt}
\begin{tabular*}{\textwidth}{@{\extracolsep{\fill}}llrrrc@{}}
\toprule
Weighting scheme & Scope & L2 \(\Delta\)AUROC & L2 \(\Delta\)Capture@20 (pp) & Max shift & CI \(>0\) \\
\midrule
Expert pool (within-pool)
& 20 runs (+unif.)
& $[+.0841,\,+.0923]$
& $[+16.53,\,+18.22]$
& $.0046$ / $0.93$\,pp
& 21/21 \\
Non-expert pool (within-pool)
& 22 runs (+unif.)
& $[+.0577,\,+.0640]$
& $[+11.67,\,+12.92]$
& $.0033$ / $0.65$\,pp
& 23/23 \\
\addlinespace[3pt]
Combined 21-reader, ratio 0.25
& Exp.\,:\,Non-exp.
& \ci{+.0657}{+.0404}{+.0940}
& \ci{+13.22}{+8.29}{+18.82}
& n/a
& 5/5 \\
Combined 21-reader, ratio 0.50
& Exp.\,:\,Non-exp.
& \ci{+.0691}{+.0444}{+.0967}
& \ci{+13.86}{+9.03}{+19.37}
& n/a
& 5/5 \\
Combined 21-reader, ratio 1.00
& Uniform (21)
& \ci{+.0736}{+.0490}{+.1012}
& \ci{+14.68}{+9.89}{+20.16}
& $.0000$ / $0.00$\,pp
& 5/5 \\
Combined 21-reader, ratio 2.00
& Exp.\,:\,Non-exp.
& \ci{+.0781}{+.0531}{+.1060}
& \ci{+15.53}{+10.54}{+21.06}
& n/a
& 5/5 \\
Combined 21-reader, ratio 4.00
& Exp.\,:\,Non-exp.
& \ci{+.0819}{+.0555}{+.1107}
& \ci{+16.20}{+10.95}{+21.96}
& n/a
& 5/5 \\
\bottomrule
\end{tabular*}
\caption{Reverberi reader-weighting sensitivity under the fixed-additive policy
\(S=U+T\). The top two rows summarize minimum and maximum point estimates and
maximum absolute shifts relative to uniform sampling across all within-pool
unequal-workload runs (halving or doubling each reader's weight in turn); the
bottom five rows report point estimates and pointwise 95\% confidence intervals
across expert-to-non-expert weighting ratios in the pooled 21-reader set. Max
shift reports maximum absolute AUROC / Capture@20 deviations from uniform
sampling; CI \(>0\) counts runs with strictly positive AUROC and five-budget
Capture intervals in the top two rows (including uniform sampling) and positive
Capture budgets out of five in the bottom five rows.}
\label{tab:reader-weights}
\end{table}

\subsection{Integrated Queue versus Dissent-Only Queue in Held-Out PSG}
\label{sec:psg-s-vs-t}

Pairing the fixed-additive queue \(S=U+T\) directly against the dissent-only
queue \(T\) on the same 164,779 PSG epochs and 10,000 two-stage bootstrap
replicates increased full-queue original AI-error AUROC by \(+.1435\) (95\% CI
\([+.1195,\,+.1655]\)). Table~\ref{tab:psg-s-vs-t} summarizes all five audit
budgets. Because technician-modified epochs account for 10.15\% of the cohort
(16,723 of 164,779), any budget at or above 20\% includes every modified epoch
in both queues, so the entire \(+10.70\) pp gain at 20\% capacity arises from
model risk ordering the remaining unmodified epochs (6,883.4 versus 2,903.1
expected AI errors captured among unmodified epochs). At 10\% capacity, the
cross-stratum boundary tie at \(S=1\) between \((U=0,T=1)\) and \((U=1,T=0)\)
epochs yields a modest point gain (\(+0.14\) pp) whose five-budget simultaneous
band crosses zero (\([-1.64,\,+1.92]\)).

\begin{table}[htbp]
\centering
\small
\begin{tabular*}{\textwidth}{@{\extracolsep{\fill}}lrrrrr@{}}
\toprule
Audit budget & Risk \(U\) (\%) & Dissent \(T\) (\%) & Integrated \(S\) (\%) & \(S - T\) (pp) [95\% CI] & Simultaneous 95\% band (pp) \\
\midrule
5\%  & 12.50 & 14.20 & 15.53 & \ci{+1.33}{+0.39}{+2.38}  & $[+0.06,\,+2.60]$ \\
10\% & 23.96 & 28.40 & 28.54 & \ci{+0.14}{+0.03}{+2.71}  & $[-1.64,\,+1.92]$ \\
20\% & 43.36 & 36.63 & 47.33 & \ci{+10.70}{+6.94}{+14.06} & $[+6.17,\,+15.23]$ \\
30\% & 58.53 & 44.55 & 62.09 & \ci{+17.54}{+13.42}{+21.16} & $[+12.66,\,+22.42]$ \\
40\% & 67.95 & 52.47 & 71.02 & \ci{+18.55}{+15.35}{+21.58} & $[+14.59,\,+22.52]$ \\
\bottomrule
\end{tabular*}
\caption{Direct paired comparison of the integrated queue \(S=U+T\) versus the
dissent-only queue \(T\) on original AI-error Capture in held-out PSG.
Full-queue AUROC increased by \(+.1435\) (pointwise 95\% CI
\([+.1195,\,+.1655]\)). Simultaneous 95\% bands cover the five budgets within
the \(S-T\) Capture contrast under the two-stage technician--record bootstrap.}
\label{tab:psg-s-vs-t}
\end{table}

\subsection{Residual AI Errors, Final Human Errors, and Error-Type Weights}
\label{sec:residual-final}

Throughout this subsection, \(R\) and \(W\) denote post-AI error outcomes
(distinct from the reader roster \(R_i\), pairwise repair \(R_\pi\), and reader
weights \(W_r^*\) above). Let \(Q\in\{0,1\}\) indicate an uncertain post-AI
human response (\(Q=0\) identically in PSG, where every epoch receives a
definite stage) and \(D=1-Q\) indicate a definite post-AI judgment \(H\). We
define definite residual AI errors as
\(R_{\mathrm{def}}=E\cdot D\cdot\mathbf{1}(H\neq Y)\), total uncorrected
residual AI errors as \(R=R_{\mathrm{def}}+E\cdot Q\), definite post-AI final
human errors as \(W=D\cdot\mathbf{1}(H\neq Y)=R_{\mathrm{def}}+N\) (where
\(N=(1-E)\cdot W\) captures human overrides of correct AI predictions), and
corrected AI errors as \(C=E-R\). In Reverberi, \(H\), \(T\), and these outcomes
are evaluated jointly for each sampled reader realization, with the Capture
denominator computed within each realization before averaging.

Keeping all rankings and resampling designs unchanged,
Table~\ref{tab:residual-final} shows that at 20\% capacity \(S=U+T\) reduces
residual AI-error Capture relative to \(U\) in both PSG (\(-5.62\) pp) and
Reverberi (\(-11.56\) pp expert; \(-13.84\) pp non-expert), because upweighting
\(T=1\) moves dissenting items ahead of unmodified residual AI errors (in
binary tasks like Reverberi, definite opposition to an AI error always corrects
it so every residual error has \(T=0\); in multiclass PSG, most technician edits
likewise correct the AI error rather than leaving a residual error). By contrast, when the audit target is all definite post-AI
final human errors \(W\), \(S=U+T\) achieves positive net gains at 20\% capacity
by surfacing erroneous human overrides \(N\). In PSG, final-error AUROC rises
from .7078 to .7358 (\(+.0279\), 95\% CI \([+.0132,\,+.0472]\)) and 20\% Capture
rises by \(+4.05\) pp (\([+1.65,\,+6.89]\); \(+11.44\) pp above \(T\) alone),
while Reverberi final-error Capture rises by \(+18.76\) pp for experts
(\(+14.12\) expected errors, comprising \(+5.54\) \([+2.26,\,+9.54]\) false
negatives (FN) and \(+8.57\) \([+4.46,\,+13.25]\) false positives (FP)) and
\(+22.86\) pp for non-experts (\(+20.62\) expected errors, comprising \(+9.22\)
\([+4.71,\,+14.52]\) FN and \(+11.40\) \([+6.75,\,+16.68]\) FP). Across five
hypothetical FN-to-FP value ratios \(\rho\in\{0.25,0.5,1,2,4\}\), weighted
expected final-error capture \(\rho\,\Delta_{\mathrm{FN}}+\Delta_{\mathrm{FP}}\)
remains strictly positive in both Reverberi groups while weighted definite
residual capture remains strictly negative (Table~\ref{tab:fn-fp-sensitivity});
these scenarios illustrate sensitivity rather than empirically calibrated
clinical severity.

\begin{table}[htbp]
\centering
\small
\textit{Panel A: Residual AI errors (\(R\)) and post-AI final human errors (\(W\)) at 20\% audit capacity.}
\par\smallskip
\begin{tabular*}{\textwidth}{@{\extracolsep{\fill}}lrrr@{}}
\toprule
Setting and outcome (20\% capacity) & Risk \(U\) (\%) & Integrated \(U+T\) (\%) & \((U+T) - U\) (pp) [95\% CI] \\
\midrule
Held-out PSG, residual AI errors (\(R\)) & 37.59 & 31.97 & \ci{-5.62}{-9.02}{-3.50} \\
Held-out PSG, post-AI final human errors (\(W\)) & 39.65 & 43.70 & \ci{+4.05}{+1.65}{+6.89} \\
\addlinespace[3pt]
Reverberi expert, residual AI errors (\(R\)) & 24.83 & 13.27 & \ci{-11.56}{-14.31}{-9.04} \\
Reverberi expert, definite post-AI final human errors (\(W\)) & 24.49 & 43.24 & \ci{+18.76}{+12.35}{+25.85} \\
\addlinespace[3pt]
Reverberi non-expert, residual AI errors (\(R\)) & 25.08 & 11.24 & \ci{-13.84}{-17.13}{-10.99} \\
Reverberi non-expert, definite post-AI final human errors (\(W\)) & 24.54 & 47.41 & \ci{+22.86}{+16.71}{+29.69} \\
\bottomrule
\end{tabular*}
\par\medskip
\textit{Panel B: Complete five-budget post-AI final human error (\(W\)) Capture in held-out PSG.}
\par\smallskip
\footnotesize
\setlength{\tabcolsep}{3.5pt}
\begin{tabular*}{\textwidth}{@{\extracolsep{\fill}}lrrrrr@{}}
\toprule
Budget & Risk \(U\) (\%) & Dissent \(T\) (\%) & Integrated \(U+T\) (\%) & \((U+T) - U\) (pp) [95\% CI] & \((U+T) - T\) (pp) [95\% CI] \\
\midrule
5\%  & 11.03 & 11.78 & 10.74 & \ci{-0.29}{-1.05}{+0.43} & \ci{-1.04}{-1.99}{-0.09} \\
10\% & 21.31 & 23.57 & 23.43 & \ci{+2.12}{-0.61}{+4.37} & \ci{-0.14}{-1.43}{+2.81} \\
20\% & 39.65 & 32.26 & 43.70 & \ci{+4.05}{+1.65}{+6.89} & \ci{+11.44}{+7.77}{+14.66} \\
30\% & 54.97 & 40.73 & 59.47 & \ci{+4.50}{+2.28}{+7.39} & \ci{+18.74}{+14.90}{+22.03} \\
40\% & 65.02 & 49.20 & 69.03 & \ci{+4.01}{+2.22}{+6.49} & \ci{+19.83}{+16.98}{+22.49} \\
\bottomrule
\end{tabular*}
\caption{Evaluation of uncorrected residual AI errors (\(R\), including
uncertain responses in Reverberi) and definite post-AI final human errors
(\(W\)) under the fixed-additive policy \(S=U+T\). All intervals are paired
pointwise 95\% bootstrap confidence intervals using the same resampling design
as the primary analysis. In Panel B, five-budget simultaneous band lower bounds
for \((U+T)-U\) are positive at 20\% (\(+0.78\) pp), 30\% (\(+1.28\) pp), and
40\% (\(+1.35\) pp), and cross zero at 5\% and 10\%.}
\label{tab:residual-final}
\end{table}

\begin{table}[htbp]
\centering
\footnotesize
\setlength{\tabcolsep}{3.5pt}
\begin{tabular*}{\textwidth}{@{\extracolsep{\fill}}rcccc@{}}
\toprule
& \multicolumn{2}{c}{Final human errors \(W\)} & \multicolumn{2}{c}{Definite residual AI errors \(R_{\mathrm{def}}\)} \\
\cmidrule(lr){2-3}\cmidrule(lr){4-5}
Assumed FN:FP ratio \(\rho\) & Expert [95\% CI] & Non-expert [95\% CI] & Expert [95\% CI] & Non-expert [95\% CI] \\
\midrule
0.25 & \ci{+9.96}{+6.02}{+14.44}  & \ci{+13.71}{+9.17}{+18.90}  & \ci{-3.48}{-4.98}{-2.25}  & \ci{-4.21}{-5.92}{-2.80} \\
0.50 & \ci{+11.35}{+7.30}{+15.86} & \ci{+16.01}{+11.32}{+21.32} & \ci{-4.07}{-5.69}{-2.71}  & \ci{-5.04}{-6.91}{-3.46} \\
1.00 & \ci{+14.12}{+9.38}{+19.16} & \ci{+20.62}{+14.92}{+27.03} & \ci{-5.26}{-7.28}{-3.54}  & \ci{-6.70}{-9.08}{-4.69} \\
2.00 & \ci{+19.66}{+12.53}{+27.37} & \ci{+29.84}{+20.71}{+40.61} & \ci{-7.63}{-10.70}{-5.10} & \ci{-10.01}{-13.73}{-6.89} \\
4.00 & \ci{+30.75}{+17.79}{+45.88} & \ci{+48.27}{+30.97}{+69.18} & \ci{-12.38}{-17.77}{-8.00} & \ci{-16.65}{-23.46}{-11.10} \\
\bottomrule
\end{tabular*}
\caption{Hypothetical FN:FP value-ratio sensitivity in Reverberi at 20\% audit
capacity. Cells report the expected weighted capture increment
\(\rho\,\Delta_{\mathrm{FN}}+\Delta_{\mathrm{FP}}\) (in expected cases among
472 cases) for \(U+T\) minus \(U\) with pointwise 95\% confidence intervals. At
\(\rho=1\), unweighted increments decompose into \(+5.54\) FN / \(+8.57\) FP for
experts and \(+9.22\) FN / \(+11.40\) FP for non-experts. Definite residual AI
errors \(R_{\mathrm{def}}\) restrict \(R\) to definite erroneous post-AI human
judgments, excluding uncertain responses.}
\label{tab:fn-fp-sensitivity}
\end{table}

\subsection{Equal-Coverage Slot Savings and Break-Even Cost Margins in PSG}
\label{sec:slot-cost}

Because per-epoch audit durations were not recorded, we inverted each discrete
fractional-tie capture curve within every bootstrap replicate to find the slot
fraction needed for \(S=U+T\) (and \(T\) alone) to match the error coverage
achieved by risk alone \(U\) at 20\% capacity (Table~\ref{tab:slot-breakeven}).
Under \(S=U+T\), matching the original-AI-error coverage achieved by \(U\) at
20\% capacity required 17.72\% of slots (11.40\% fewer slots, 95\% CI
\([4.31\%,\,21.78\%]\), tolerating up to \(+12.9\%\) \([+4.5\%,\,+27.8\%]\)
higher mean per-item cost at equal fixed overhead), and matching the final
human-error coverage achieved by \(U\) at 20\% capacity required 17.82\% of
slots (10.88\% fewer slots, 95\% CI \([4.48\%,\,18.72\%]\), tolerating up to
\(+12.2\%\) \([+4.7\%,\,+23.0\%]\) higher mean per-item cost). By contrast, \(T\) alone required
28.50\% and 28.73\% of slots. These thresholds quantify added-audit slot
tradeoffs rather than measured staff time, upstream technician effort, or net
clinical cost-effectiveness.

\begin{table}[htbp]
\centering
\footnotesize
\setlength{\tabcolsep}{2.5pt}
\begin{tabular*}{\textwidth}{@{\extracolsep{\fill}}llrrr@{}}
\toprule
Target (matched to \(U\) at 20\%) & Queue & Required slots (\%) & Slot reduction (\%) & Break-even cost margin \\
\midrule
Original AI errors (\(E\)) & Risk \(U\) (anchor) & 20.00 (fixed) & 0.00 (anchor) & n/a \\
Original AI errors (\(E\)) & Dissent \(T\) alone & \ci{28.50}{20.93}{34.19} & \ci{-42.51}{-70.94}{-4.63} & n/a \\
Original AI errors (\(E\)) & Integrated \(U+T\) & \ci{17.72}{15.64}{19.14} & \ci{+11.40}{+4.31}{+21.78} & \ci{+12.9\%}{+4.5\%}{+27.8\%} \\
\addlinespace[3pt]
Post-AI final human errors (\(W\)) & Risk \(U\) (anchor) & 20.00 (fixed) & 0.00 (anchor) & n/a \\
Post-AI final human errors (\(W\)) & Dissent \(T\) alone & \ci{28.73}{22.61}{33.42} & \ci{-43.63}{-67.11}{-13.03} & n/a \\
Post-AI final human errors (\(W\)) & Integrated \(U+T\) & \ci{17.82}{16.26}{19.10} & \ci{+10.88}{+4.48}{+18.72} & \ci{+12.2\%}{+4.7\%}{+23.0\%} \\
\bottomrule
\end{tabular*}
\caption{Equal-coverage audit slot efficiency and unit-cost break-even
thresholds in held-out PSG. Within each technician--record bootstrap replicate,
exact inverse fractional-tie curves determine the slot fraction needed to match
risk-only coverage at 20\% capacity. Positive slot reduction indicates fewer
reviewed epochs; the break-even margin gives the maximum relative increase in
mean per-item audit cost under equal fixed overhead for total added-audit cost
to remain no higher than \(U\).}
\label{tab:slot-breakeven}
\end{table}

\FloatBarrier

\section{Ethics and Data Governance Details}
\label{sec:ethics-governance}

The three retrospective datasets are secondary analyses of previously published
studies reporting their own ethical oversight. Reverberi reports institutional
review and written informed consent for its controlled reader study
\citep{reverberi2022collaboration}; Collab-CXR reports an exempt MIT protocol
and radiologist consent \citep{moehring2025collabcxr}; and Fogliato reports
Carnegie Mellon University institutional review board (IRB) approval and
crowdworker consent for public data sharing \citep{fogliato2021impact} (it is
not a clinical-reader study).

For the held-out inpatient PSG study (ethics approval details in the main
Ethical Statement), source documentation verified technician roles, uniform
training, and data-use permissions. The publicly released de-identified PSG
score tables retain only pseudonymous identifiers, AI-error status, model risk,
and binary modification flags to reproduce the original AI-error analyses under
non-commercial research and non-redistribution terms; raw PSG recordings and
full multiclass stage predictions required for secondary final-error and
residual-error breakdowns remain under local institutional governance and are
summarized in aggregate in Section~\ref{sec:psg-operational}. This study
evaluates post-decision queue ordering rather than clinical disposition,
cost-effectiveness, or patient outcomes, and the Fogliato rearrest analysis does
not license judicial deployment.

\end{document}